\documentclass[10pt,letterpaper]{article}
\ifdefined\pdfminorversion\pdfminorversion=7\fi
\usepackage[T1]{fontenc}
\usepackage{times}
\usepackage[nopatch=eqnum]{microtype}
\usepackage{graphicx,booktabs,amsmath,amssymb,xcolor,placeins}
\usepackage[font=small,labelfont=bf,labelsep=period,skip=6pt]{caption}
\usepackage[authoryear,round]{natbib}
\usepackage[hidelinks,hyperfootnotes=false]{hyperref}

\usepackage{amsmath,amsfonts,bm}

\def\eqref#1{equation~\ref{#1}}

\def\1{\bm{1}}

\def\vp{{\bm{p}}}

\def\vs{{\bm{s}}}

\def\vu{{\bm{u}}}

\def\vw{{\bm{w}}}
\def\vx{{\bm{x}}}
\def\vy{{\bm{y}}}

\DeclareMathAlphabet{\mathsfit}{\encodingdefault}{\sfdefault}{m}{sl}
\SetMathAlphabet{\mathsfit}{bold}{\encodingdefault}{\sfdefault}{bx}{n}

\hypersetup{
  pdftitle={Image2MUA: Generative Modeling of Trial-Level Macaque MUA with Area-Structured Visual Expert Routing},
  pdfauthor={Yifei Jiang, Mingliang Xu, Shaocheng Ma, Guoxin Zhang, Fei He},
  pdfkeywords={Neural encoding, generative modeling, population backbone, expert routing, flow matching, diffusion}
}
\newcommand{\modelname}{\textsc{Image2MUA}}
\newcommand{\mcp}{\mathrm{MCP}}
\newcommand{\Real}{\mathbb{R}}

\makeatletter
\renewcommand{\section}{\@startsection{section}{1}{0pt}{-9pt plus 2pt minus 1pt}{3pt}{\large\bfseries\raggedright}}
\renewcommand{\subsection}{\@startsection{subsection}{2}{0pt}{-7pt plus 2pt minus 1pt}{2pt}{\normalsize\bfseries\raggedright}}
\renewcommand{\paragraph}{\@startsection{paragraph}{4}{0pt}{5pt plus 1pt minus 1pt}{-0.5em}{\normalsize\bfseries}}
\makeatother
\renewcommand{\footnotesize}{\fontsize{9}{10.5}\selectfont}
\renewcommand{\tiny}{\fontsize{6}{7}\selectfont}
\begin{document}
\twocolumn[%
\begin{minipage}{\textwidth}
\centering
{\fontsize{17}{20}\selectfont\bfseries
Image2MUA: Generative Modeling of Trial-Level Macaque MUA\\
with Area-Structured Visual Expert Routing\par}
\vspace{10pt}
{\normalsize\bfseries
Yifei Jiang\textsuperscript{1,2,3,*}\quad
Mingliang Xu\textsuperscript{1,4,*,\(\dagger\)}\quad
Shaocheng Ma\textsuperscript{1,5}\quad
Guoxin Zhang\textsuperscript{1}\quad
Fei He\textsuperscript{1,6,\(\dagger\)}\par}
\vspace{5pt}
{\small
\textsuperscript{1}SiClink\qquad
\textsuperscript{2}University of Michigan, Ann Arbor\qquad
\textsuperscript{3}Shanghai Jiao Tong University\\
\textsuperscript{4}University of Science and Technology of China\qquad
\textsuperscript{5}Shanghai Maritime University\qquad
\textsuperscript{6}ShanghaiTech University\par}
\vspace{4pt}
{\small\textsuperscript{*}Yifei Jiang and Mingliang Xu contributed equally.\qquad
\textsuperscript{\(\dagger\)}Corresponding authors: Mingliang Xu and Fei He.\par}
\vspace{9pt}\hrule height .45pt
\end{minipage}
\vspace{12pt}
]

\begin{abstract}
Neural encoding models have become essential tools for studying how the primate ventral stream represents natural images across V1, V4, and IT.
Existing approaches, however, focus predominantly on conditional mean responses, overlooking coordinated variability across trials and how distinct cortical areas rely on different visual features.
To bridge this gap, we introduce \modelname{}, a unified neural population backbone that models simultaneous multi-unit activity (MUA) across V1, V4, and IT from one response per training image.
Central to our architecture is combining population self-attention with a factorized channel and image router over visual experts, supporting deterministic regression alongside Gaussian, diffusion, and rectified flow objectives without redesign.
Across two macaques, \modelname{} outperforms evaluated external encoders on mean prediction under deterministic and top generative heads, recovers joint population response distributions, and matches the distribution of images decoded from recorded MUA by frozen downstream decoders.
Moreover, learned routing reveals a reproducible ventral stream hierarchy across V1, V4, and IT, and route masking across generative heads confirms that this functional division of labor is critical for downstream visual reconstruction.
\end{abstract}

\section{Introduction}
Given an image, we aim to model and generate simultaneous neural population response distributions across the primate ventral stream. Primary visual cortex (V1), V4, and inferior temporal (IT) cortex span successive visual stages, from local attributes in V1 through shape-sensitive features in V4 to tolerant object codes in IT \citep{felleman1991distributed,pasupathy2002population,yamins2014performance}. Repeated presentations of the same image nevertheless elicit variable multi-unit activity (MUA) \citep{churchland2010stimulus}. Modeling these trial-level responses entails capturing each channel's response distribution and coordinated cross-channel fluctuations.

Visual encoding models based on task-optimized features, flexible readouts, and attention achieve strong mean prediction \citep{yamins2014performance,klindt2017neural,schrimpf2018brainscore,lin2025selfattention,adeli2025transformer}. Generative population models extend encoding to image-conditioned response distributions in mouse visual cortex \citep{bashiri2021flow} and macaque V1 \citep{shrinivasan2023sampling}; the former learns without repeated training trials. We ask how a single architecture can jointly model trial-level MUA across V1, V4, and IT, align with recorded populations in both neural statistics and downstream decoding, and reveal whether modeling different cortical areas relies on distinct visual features.

Adaptive stimulus synthesis has revealed visual preferences beyond familiar object categories \citep{ponce2019evolving,bardon2022face}, motivating models with explicit visual feature routing. We introduce \modelname{}, a general neural population backbone combining population self-attention with a factorized router over four visual experts via stable channel preferences and a shared image adjustment. Trained from one response per image, this backbone accommodates deterministic regression, independent and joint Gaussian factor likelihoods, diffusion, and rectified flow without architectural redesign. Our contributions are threefold:
\begin{itemize}
\item We introduce a unified neural population backbone with factorized channel and image routing over visual experts that models simultaneous V1, V4, and IT MUA from one response per training image across deterministic and generative objectives, faithfully recovering recorded response distributions across trials while achieving strong mean encoding when averaged across samples.
\item We validate the generated signals with existing frozen image decoders, showing that reconstructed images closely match those decoded directly from recorded MUA in both local visual appearance and semantics while reproducing the empirical distribution of images decoded from individual trials.
\item Across generative heads, V1, V4, and IT specialize in distinct visual experts, and masking individual area routes confirms that this functional division of labor plays a critical role in downstream image decoding.
\end{itemize}

\section{Related Work}
\paragraph{Image-to-neural encoding.} Task-driven visual features predict responses across visual cortex \citep{yamins2014performance,schrimpf2018brainscore}, with further gains from flexible readouts and contextual attention \citep{klindt2017neural,willeke2022sensorium,lin2025selfattention}, including the Transformer Brain Encoder (TBE) over retinotopic features for high-level functional magnetic resonance imaging (fMRI) \citep{adeli2025transformer}. The THINGS Ventral-stream Spiking Dataset (TVSD) provides simultaneous V1, V4, and IT MUA with array-specific Inception-v1 encoders \citep{papale2025tvsd}. Together, these studies predict conditional mean responses; our focus is on joint trial-level distributions and each channel's mixture of visual representations.
\paragraph{Generative neural population models.} \citet{bashiri2021flow} combine per-neuron normalizing flows with Gaussian factor analysis to model joint mouse visual responses without repeated training presentations, using cortical coordinates to guide receptive fields and recover area-structured factors. \citet{shrinivasan2023sampling} treat neural activity as latent variables in a joint image--response model using approximate posterior sampling. Related flows map between image and fMRI latents \citep{mai2026neuroflow} or forecast blood oxygen level dependent (BOLD) dynamics \citep{rogalla2026autoregressive}, while \citet{hidalgo2026trial} predict single-trial activity from simultaneously recorded layers or areas. Our task instead generates joint MUA conditioned solely on the image, without observing neural activity from the target trial. Rather than tying the architecture to one generative family, we evaluate a formulation-agnostic visual-expert-routed backbone across joint Gaussian factor likelihood, denoising diffusion \citep{ho2020denoising,song2021denoising}, and rectified flow matching \citep{liu2023rectified,lipman2023flowmatching}, while examining how learned visual expert routing organizes across cortical areas and contributes to downstream image decoding.

\paragraph{Mixture-of-experts routing.} Mixture of experts (MoE) models combine specialized predictors with input-dependent weights \citep{jacobs1991adaptive}; sparse MoEs scale Transformers via routed feedforward networks (FFNs) \citep{shazeer2017outrageously,fedus2022switch} or attention mixtures \citep{zhang2022mixtureattention,csordas2024switchhead}. In \modelname{}, visual expert routing serves a complementary role: each cross-attention expert attends to one frozen visual feature source, and per-channel routing weights mix all four experts to reflect each channel's visual preferences, while a separate sparse FFN MoE provides nonlinear capacity.

\section{Method}
\label{sec:method}

\subsection{Problem Setting and Overview}
For an animal with \(C\) retained channels, we observe single-presentation pairs \(\mathcal D=\{(\vx_i,\vy_{0,i})\}\), where \(\vx_i\) is an image and \(\vy_{0,i}\in\Real^C\) is one simultaneous V1/V4/IT MUA response vector. Model fitting and checkpoint selection use single presentations only; repeated test responses are reserved for reliability-based channel screening and evaluation. From \(\mathcal D\), we learn the conditional population distribution \(p_\theta(\vy_0\mid\vx)\).

\begin{figure*}[t]
\centering
\includegraphics[width=.96\linewidth]{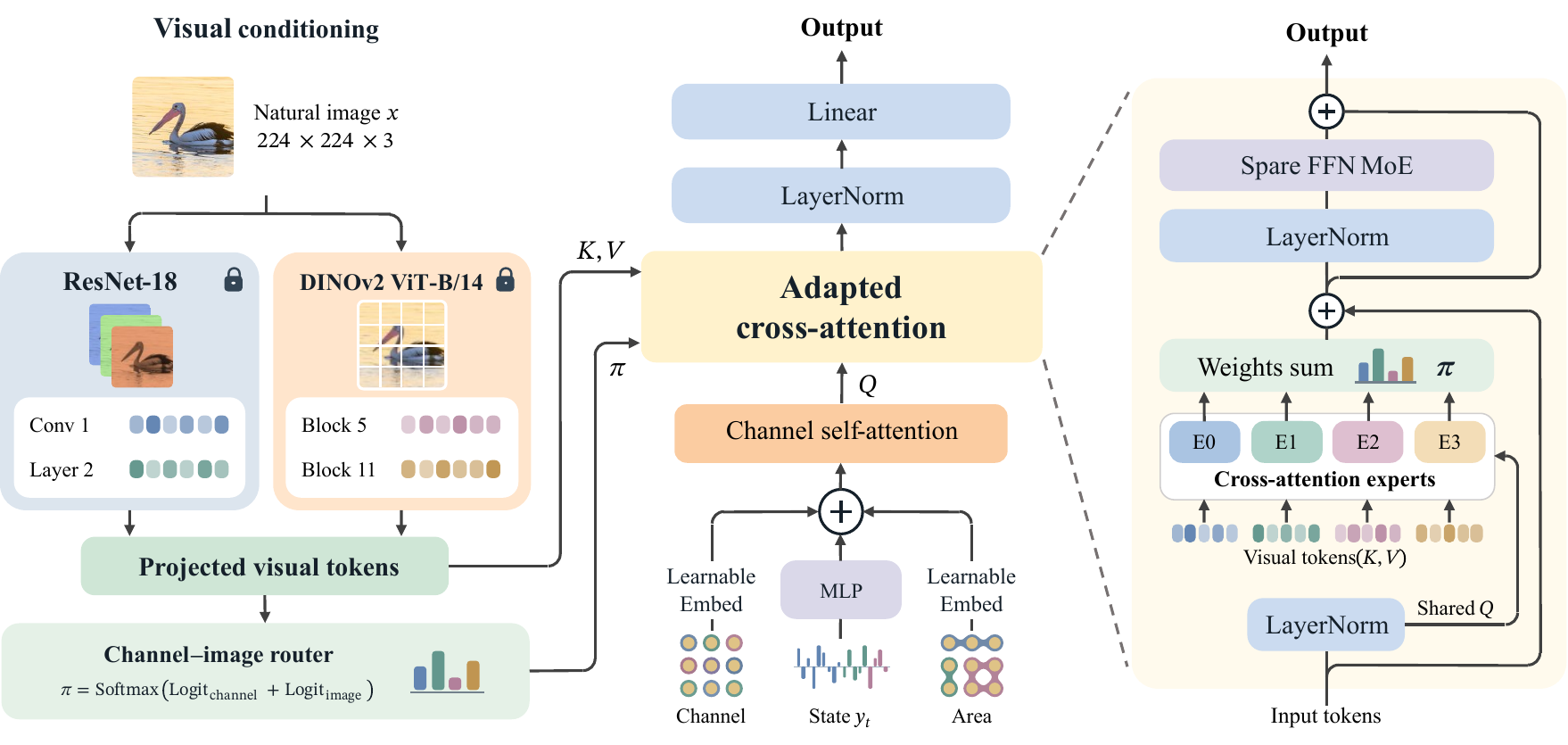}
\caption{\textbf{\modelname{} architecture overview.}
\emph{Left:} Frozen ResNet-18 (Conv~1, Layer~2) and DINOv2 ViT-B/14 (Block~5, Block~11) project to visual tokens ($K, V$); a factorized channel--image router outputs weights $\pi$.
\emph{Center:} Channel tokens sum channel, state ($y_t$), and area embeddings, followed by channel self-attention, adapted cross-attention, LayerNorm, and linear head.
\emph{Right:} Shared queries $Q$ attend to four cross-attention experts, mix via $\pi$, and pass through a sparse FFN MoE.}
\label{fig:overview}
\end{figure*}

\modelname{} represents the population as \(C\) channel tokens processed by population self-attention, a factorized router over four frozen visual feature banks (ResNet-18 conv1/layer2 and DINOv2 blocks 5/11, denoted E0--E3~\citep{he2016resnet,oquab2024dinov2}), and a sparse FFN MoE (Figure~\ref{fig:overview}). Swapping only the output head and training loss adapts this shared backbone across deterministic regression, Gaussian likelihood, diffusion, and rectified flow formulations.

\subsection{Channel Tokens and Visual Expert Routing}
\label{sec:router}
For image \(\vx_i\), each channel \(c\in\{1,\dots,C\}\) (in cortical area \(r_c\in\{\mathrm{V1},\mathrm{V4},\mathrm{IT}\}\)) is represented by a \(d\)-dimensional token constructed by summing learned embeddings:
\begin{equation}
h^{(0)}_{i,c,t}
= \psi_{\mathrm{ch}}(c)
+ \psi_{\mathrm{area}}(r_c)
+ \psi_{\mathrm{state}}(y_{i,c,t})
+ \psi_{\mathrm{time}}(t),
\label{eq:channel-token}
\end{equation}
where \(\psi_{\mathrm{ch}}(c)\) encodes channel identity, \(\psi_{\mathrm{area}}(r_c)\) encodes cortical area, and \(\psi_{\mathrm{state}}(y_{i,c,t})\) and \(\psi_{\mathrm{time}}(t)\) embed the noisy response coordinate and time step for diffusion and flow matching (zeroed for regression and Gaussian heads). Stacking all \(C\) tokens into \(H^{(0)}_{i,t}\in\Real^{C\times d}\), population self-attention jointly updates every channel state to model cross-channel interactions, producing \(h_{i,c,t}=\operatorname{SelfAttn}(H^{(0)}_{i,t})_c\).

\begin{figure*}[t]
\centering
\includegraphics[width=\linewidth]{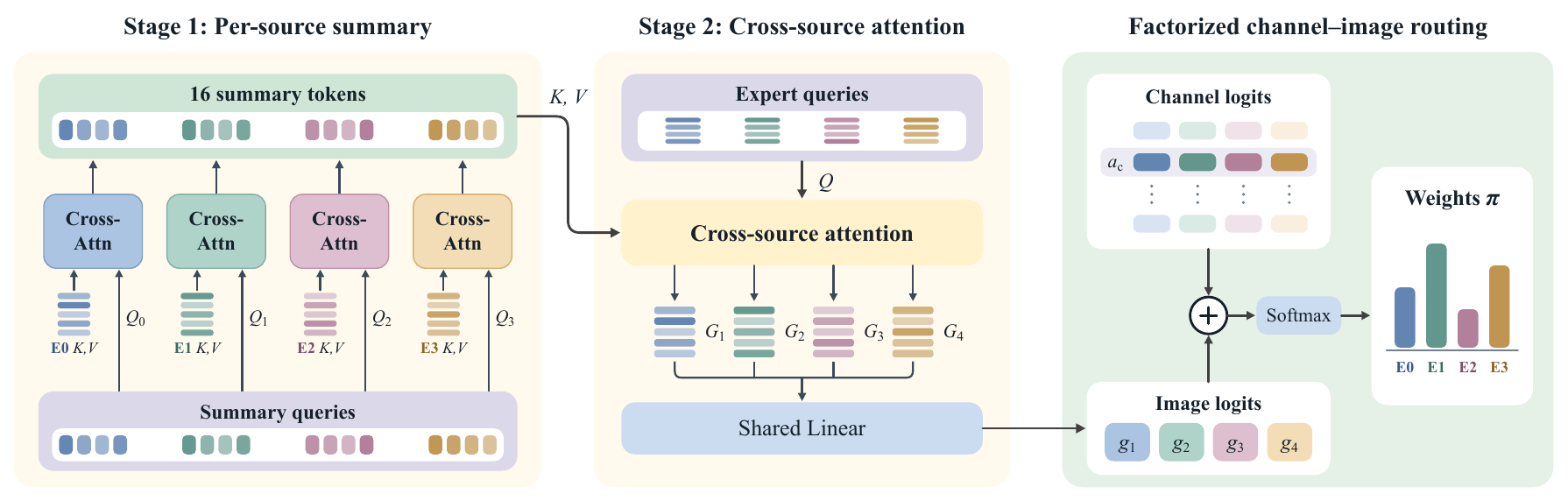}
\caption{\textbf{Two-stage image router.} Per-source summary attention yields
16 tokens, to which four expert queries jointly attend to produce $G_1$--$G_4$.
A shared readout maps them to $g_1$--$g_4$, which combine with channel routing
logits to weight E0--E3.}
\label{fig:router}
\end{figure*}

Each frozen visual bank E0--E3 is projected to width \(d\), yielding visual tokens \(F_{i,e}\) for \(e\in\{0,1,2,3\}\). To combine channel-specific visual preferences with shared image-dependent adjustments, we factorize the mixing probability for channel \(c\), image \(\vx_i\), and expert \(e\) as
\begin{equation}
\pi_{i,c,e}=\operatorname{softmax}_{e}\!\left(a_{c,e}+g_{\phi,e}(\vx_i)\right).
\label{eq:visual-routing}
\end{equation}
Here \(a_{c,:}\in\Real^4\) are learned per-channel routing logits, and \(g_\phi(\vx_i)\in\Real^4\) is produced by a lightweight two-stage attention router that summarizes each visual bank and attends across the four summaries before a shared linear readout (Figure~\ref{fig:router}). Thus \(\pi_{i,c,e}\) depends solely on channel identity and the image.

Each channel token \(h_{i,c,t}\) then queries all four visual banks through separate trainable cross-attention experts and combines their outputs with its own routing weights \(\pi_{i,c,e}\):
{\small\begin{equation}
\tilde h_{i,c,t}=h_{i,c,t}+\sum_{e=0}^{3}\pi_{i,c,e}\operatorname{CrossAttn}_e(\operatorname{LN}(h_{i,c,t}),F_{i,e}).
\label{eq:visual-fusion}
\end{equation}}
Finally, a sparse FFN MoE (one shared FFN plus the top-2 of six routed FFNs) transforms \(\tilde h_{i,c,t}\) before the output head.

\subsection{Compatible Response Formulations}
\label{sec:formulations}

The shared backbone maps visually conditioned channel states to population outputs under five interchangeable objectives, all trained from single-presentation pairs $(\vx_i,\vy_{0,i})$:

\paragraph{Regression and Gaussian heads.}
With state and time embeddings zeroed, a linear head yields deterministic predictions $\hat\vy(\vx)$ trained with area-balanced MSE (\textbf{Det-MSE}). Adding a softplus variance head $v(\vx)$ defines a conditionally independent Gaussian $p(\vy\mid\vx)=\mathcal N(\vy;\mu(\vx),\operatorname{diag}v(\vx))$ trained by area-balanced negative log-likelihood (\textbf{Gaussian (indep.)}). To model cross-channel covariation parametrically, \textbf{Gaussian factor} adds a shared low-rank loading matrix $L\in\Real^{C\times r}$ with $p(\vy\mid\vx)=\mathcal N(\vy;\mu(\vx),LL^\top+\operatorname{diag}v(\vx))$, trained by joint Gaussian negative log-likelihood (Appendix~\ref{app:regional-metrics}).

\paragraph{Diffusion and flow-matching heads.}
Retaining state and time embeddings allows the backbone to parameterize nonparametric joint generators. Under denoising diffusion (\textbf{DDPM}), the backbone predicts noise $\boldsymbol\epsilon$ across a 1,000-step linear schedule and generates trials via 50-step DDIM sampling \citep{ho2020denoising,song2021denoising}. Under our default conditional rectified flow (\textbf{Flow matching}), for $\boldsymbol{\epsilon}\sim\mathcal N(0,I_C)$ and $t\sim\mathcal U[0,1]$, we define the linear path and target velocity
\begin{equation}
\vy_t=(1-t)\vy_0+t\boldsymbol{\epsilon},\qquad
\vu_t=\boldsymbol{\epsilon}-\vy_0,
\label{eq:flowpath}
\end{equation}
and fit $v_\theta(\vy_t,t,\vx)\approx\vu_t$ by area-balanced velocity MSE:
\begin{equation}
\mathcal{L}_{\mathrm{FM}}=
\mathbb E\!\left[
\frac{1}{3}\sum_r\frac{1}{|C_r|}
\left\|
 v_{\theta,C_r}(\vy_t,t,\vx)-\vu_{t,C_r}
\right\|_2^2
\right],
\label{eq:flowloss}
\end{equation}
where $C_r$ denotes channels in area $r$, preventing larger areas from dominating. At inference, a 50-step Heun solver integrates $v_\theta$ from $t=1$ to $t=0$ (Appendix~\ref{app:architecture}); independent noise draws yield coordinated trials across V1, V4, and IT.

\section{Experimental Setup}
\label{sec:experiments}
\label{sec:setup}

\paragraph{Dataset and preprocessing.} We use MUA recordings from Monkeys F and N in TVSD \citep{papale2025tvsd}, with modified data splits and response normalization. The single-presentation training and validation sets share no classes with the repeated test set. For each recording day and channel, normalization statistics are estimated from the combined training and validation responses and applied to all three splits. Channels are retained if their mean pairwise reliability, estimated from repeated test responses, exceeds .3, leaving 606 channels for Monkey F and 722 for Monkey N. Full preprocessing and split details are provided in Appendix~\ref{app:protocol}.

\paragraph{Comparisons.} External mean-response baselines comprise ridge readouts on principal component analysis (PCA), DINOv2, and Contrastive Language-Image Pre-training (CLIP) features, a Sensorium convolutional neural network (CNN), and TBE. Table~\ref{tab:main} reports two settings separately: our class-disjoint split and the original TVSD split and preprocessing (606 channels for Monkey F and 749 for Monkey N), with a separate \modelname{} model trained under each protocol. To test backbone generality across objectives, Table~\ref{tab:marginal-quality} compares all five response formulations on the same frozen visual encoders and trainable backbone: Det-MSE, independent Gaussian, joint Gaussian factor, DDPM (with 50-step DDIM sampling, DDPM--DDIM-50), and Flow matching. Appendix~\ref{app:regional-metrics} specifies each head and its evaluation details.

\paragraph{Control experiments.} For distributional evaluation, we collapse generated samples to their image-conditioned means or independently shuffle trials within each image and channel. Additional architectural, visual-source, and routing controls are detailed in Appendices~\ref{app:protocol}, \ref{app:architecture-controls}, and~\ref{app:routing-analysis}.

\begin{table*}[t]
\caption{\textbf{Average-response MCP.} The top block compares external baselines against all five heads on the shared \modelname{} backbone under our class-disjoint split (DDPM uses DDIM-50); the bottom uses the original TVSD data split and preprocessing with a separately trained flow-matching model. Bold marks the best value(s) per column in each block (at two-decimal precision; three-decimal scores and SDs appear in Table~\ref{tab:marginal-quality} and Appendix~\ref{app:regional-metrics}).
\textsuperscript{\ensuremath{\dagger}} Inception-v1 values are as originally reported.}
\label{tab:main}
\centering
\footnotesize
\setlength{\tabcolsep}{3pt}
\begin{tabular*}{\linewidth}{@{\extracolsep{\fill}}lcccccccc@{}}
\toprule
& \multicolumn{4}{c}{Monkey F} & \multicolumn{4}{c}{Monkey N}\\
\cmidrule(lr){2-5}\cmidrule(lr){6-9}
Model & All & V1 & V4 & IT & All & V1 & V4 & IT\\
\midrule
PCA Ridge & $.26$ & $.38$ & $.12$ & $.10$ & $.17$ & $.28$ & $.08$ & $-.02$\\
DINOv2 Ridge~\citep{oquab2024dinov2} & $.46$ & $.43$ & $.44$ & $.53$ & $.49$ & $.46$ & $.49$ & $.57$\\
CLIP Ridge~\citep{radford2021clip} & $.48$ & $.43$ & $.49$ & $.60$ & $.52$ & $.47$ & $.54$ & $.62$\\
Sensorium CNN~\citep{willeke2022sensorium} & $.71$ & $.83$ & $.69$ & $.47$ & $.75$ & $.85$ & $.70$ & $.54$\\
TBE (fMRI transfer)~\citep{adeli2025transformer} & $.84$ & $.89$ & $.82$ & $.73$ & $.75$ & $.74$ & $.75$ & $.80$\\
\addlinespace[2pt]
\modelname{} (Det-MSE) & $.86$ & $.90$ & $.83$ & $\mathbf{.78}$ & $.87$ & $.90$ & $.84$ & $.81$\\
\modelname{} (Gaussian, indep.) & $.85$ & $.90$ & $.83$ & $.76$ & $.87$ & $.90$ & $.85$ & $.82$\\
\modelname{} (Gaussian factor) & $\mathbf{.87}$ & $\mathbf{.92}$ & $.84$ & $\mathbf{.78}$ & $\mathbf{.89}$ & $\mathbf{.92}$ & $.86$ & $\mathbf{.83}$\\
\modelname{} (DDPM) & $.83$ & $.87$ & $.82$ & $.76$ & $.83$ & $.86$ & $.82$ & $.75$\\
\textbf{\modelname{} (Flow matching)} & $\mathbf{.87}$ & $\mathbf{.92}$ & $\mathbf{.85}$ & $\mathbf{.78}$ & $\mathbf{.89}$ & $\mathbf{.92}$ & $\mathbf{.88}$ & $\mathbf{.83}$\\
\midrule
Inception-v1 [TVSD setting]~\citep{papale2025tvsd} & $.75^\dagger$ & $.76$ & $.74$ & $.72$ & $.76^\dagger$ & $.75$ & $.76$ & $.79$\\
\textbf{\modelname{} (Flow matching) [TVSD setting]} & $\mathbf{.87}$ & $\mathbf{.91}$ & $\mathbf{.85}$ & $\mathbf{.80}$ & $\mathbf{.89}$ & $\mathbf{.92}$ & $\mathbf{.88}$ & $\mathbf{.83}$\\
\bottomrule
\end{tabular*}
\end{table*}

\begin{figure*}[!t]
\centering
\includegraphics[width=\textwidth]{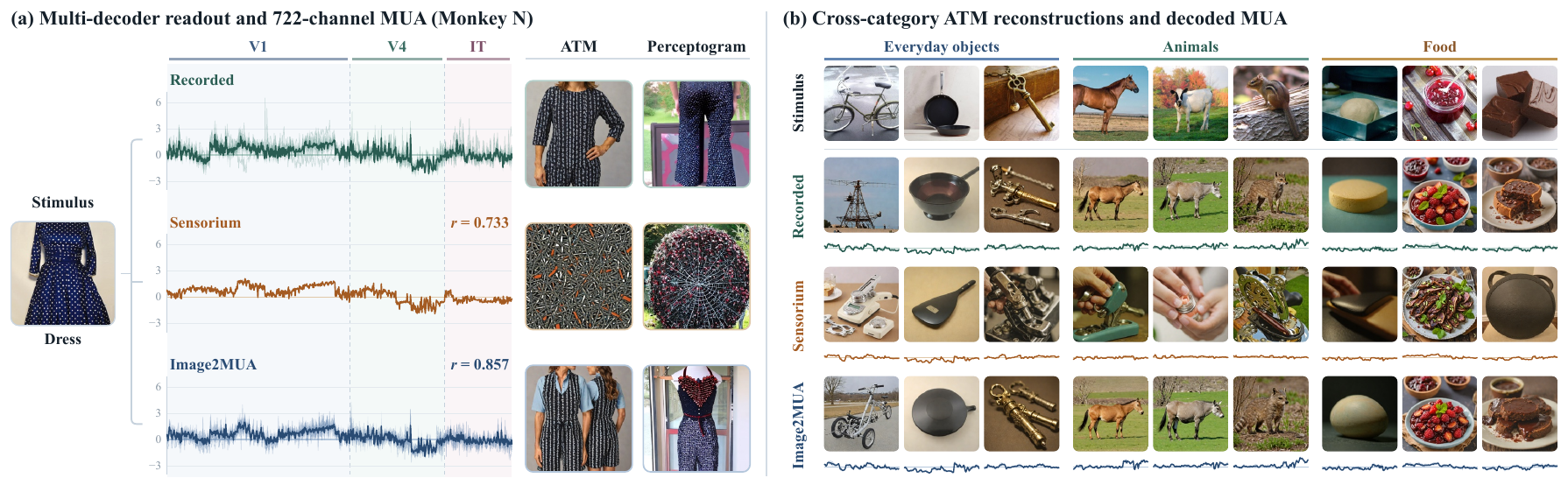}
\caption{\textbf{MUA decoding in Monkey N.} (a) ATM and Perceptogram decode the recorded mean (30 trials), one Sensorium prediction and the \modelname{} mean (30 samples). Pearson $r$ measures agreement with the recorded mean across 722 channels. (b) ATM reconstructions for nine stimuli, with the corresponding decoded MUA signals shown below each image.}
\label{fig:average-reconstruction}
\end{figure*}

\begin{figure*}[t]
\centering
\includegraphics[width=\textwidth]{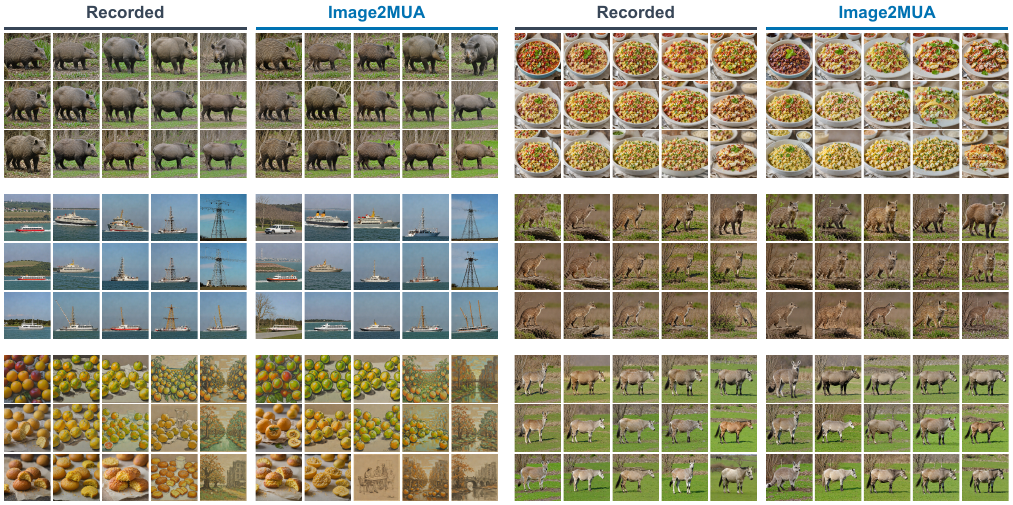}
\caption{\textbf{Single-trial image reconstructions in Monkey N.} The frozen ATM decoder decodes individual recorded trials (left) and \modelname{} samples (right, model seed 42), showing 15 unpaired reconstructions per source for six stimuli (Appendix~\ref{app:qualitative-decoding}).}
\label{fig:trial-distributions}
\end{figure*}

\paragraph{Evaluation metrics.} MCP averages channelwise correlations between recorded and predicted means across images. For stochastic models we average 15 antithetic pairs for MCP and draw 30 independent samples (IID30) for distribution metrics. The continuous ranked probability score (CRPS) evaluates each image--channel marginal against recorded trials \citep{gneiting2007strictly}. For noise correlation (NC), we convert image-averaged trial covariances to correlations and compare their off-diagonal entries by Pearson correlation (undefined for deterministic point predictions). Lower CRPS and higher MCP or NC similarity indicate closer agreement. Appendix~\ref{app:protocol} gives the estimators.

\paragraph{Cross-channel covariance MSE.}\label{sec:covariance-mse}
While NC evaluates normalized correlation structure, we also measure how closely generated trials fit the \emph{cross-channel covariance} on its original scale. For each image, we compute the trial-to-trial covariance between every pair of distinct channels $c<c'$, and let $\bar\Sigma_{cc'}$ and $\hat{\bar\Sigma}_{cc'}$ denote the image-averaged cross-channel covariances of recorded and generated responses. Across all $C(C-1)/2$ channel pairs, the target covariance MSE (Cov MSE) is
\begin{equation}
\operatorname{MSE}_{\mathrm{Cov}}
=\frac{2}{C(C-1)}\sum_{c<c'}
\left(\hat{\bar\Sigma}_{cc'}-\bar\Sigma_{cc'}\right)^2.
\label{eq:cov-mse}
\end{equation}
To remove finite-sample noise bias from 30 trials per image, we estimate Eq.~\ref{eq:cov-mse} unbiasedly via split-half cross-products over $S=20$ fixed 15/15 trial splits (Appendix~\ref{app:protocol}). Overall scores include cross-area channel pairs, whereas regional scores use within-area pairs; lower values indicate a closer covariance fit.

\begin{table*}[t]
\caption{\textbf{Shared-backbone comparison across response formulations.} All heads share \modelname{}'s encoders, routing, and backbone (DDPM uses DDIM-50; Cov MSE in $10^{-3}$; bold: best per animal; full regional results and controls appear in Appendix~\ref{app:regional-metrics}).}
\label{tab:marginal-quality}
\centering
\footnotesize
\renewcommand{\arraystretch}{1.12}
\setlength{\tabcolsep}{3pt}
\begin{tabular*}{\textwidth}{@{\extracolsep{\fill}}lrrrr@{\hspace{12pt}}rrrr@{}}
\toprule
& \multicolumn{4}{c}{Monkey F} & \multicolumn{4}{c}{Monkey N}\\
\cmidrule(lr){2-5}\cmidrule(lr){6-9}
Formulation & MCP $\uparrow$ & CRPS $\downarrow$ & NC $\uparrow$ & Cov MSE $\downarrow$ & MCP $\uparrow$ & CRPS $\downarrow$ & NC $\uparrow$ & Cov MSE $\downarrow$\\
\midrule
Det-MSE & $.860$ & $.598$ & --- & $2.3828$ & $.865$ & $.562$ & --- & $2.9161$\\
Gaussian (indep.) & $.853$ & $.443$ & $.000$ & $2.3856$ & $.871$ & $.410$ & $-.001$ & $2.9164$\\
Gaussian factor & $\mathbf{.871}$ & $\mathbf{.433}$ & $.773$ & $\mathbf{0.4074}$ & $.887$ & $\mathbf{.400}$ & $\mathbf{.778}$ & $\mathbf{0.4917}$\\
DDPM & $.833$ & $.462$ & $.770$ & $1.0111$ & $.828$ & $.454$ & $.728$ & $1.5504$\\
Flow matching & $\mathbf{.871}$ & $.434$ & $\mathbf{.814}$ & $0.5981$ & $\mathbf{.892}$ & $\mathbf{.400}$ & $.775$ & $0.9554$\\
\bottomrule
\end{tabular*}
\end{table*}

\section{Results}
\label{sec:results}

\subsection{Average-Response Prediction}
On both our class-disjoint split and the original TVSD split, \modelname{} achieves higher MCP than all evaluated external encoding baselines, both overall and in every cortical area (Table~\ref{tab:main}). Importantly, this mean-prediction advantage comes primarily from the shared backbone: even Det-MSE ($.860/.865$), independent Gaussian ($.853/.871$), and Gaussian factor ($.871/.887$) on the same backbone surpass every external baseline in Table~\ref{tab:main}, while flow matching attains the highest overall MCP ($.871/.892$; Table~\ref{tab:marginal-quality}). Additional architectural and visual-source controls appear in Appendix Table~\ref{tab:regional-metrics-overall}.

Because the TVSD Inception-v1 baseline ensembles per-array models and normalizes training data with test-set statistics (which we regard as data leakage), the bottom block of Table~\ref{tab:main} compares against its reported values using a separately trained \modelname{} under that protocol.

To probe the visual information preserved in predicted responses, we decoded MUA from the default flow-matching instantiation with two external decoders, ATM~\citep{li2024visualdecoding} and Monkey Perceptogram~\citep{fei2025perceptogram}. In Figure~\ref{fig:average-reconstruction}(a), the \modelname{} mean tracks the recorded response across channels. Both decoders recover a recognizable dress from it, whereas the Sensorium reconstructions differ visibly. The ATM examples in panel~(b) retain recognizable objects, animals, and food, though details vary. For example, the bicycle retains its wheels but the frame changes.

Compared against reconstructions decoded from recorded MUA, \modelname{} outperforms Sensorium CNN and TBE across all metrics for both decoders: with ATM, two-way CLIP accuracy, pixel correlation (PixCorr), and structural similarity (SSIM) reach $(94.62\%, .566, .622)$ versus $(71.55\%, .325, .527)$ for Sensorium CNN and $(92.34\%, .509, .592)$ for TBE, with matching gains on Perceptogram (Appendix~\ref{app:qualitative-decoding}, Table~\ref{tab:decoder-metrics}).

\subsection{Trial-Level Population Response Generation}

\paragraph{Neural response distributions.}
We first evaluate generated population responses in neural signal space across the five heads sharing the \modelname{} backbone (Table~\ref{tab:marginal-quality}). Moving from deterministic regression to probabilistic outputs markedly improves marginal response distributions (CRPS), a gain that vanishes when generated trials are collapsed to their mean (Appendix Table~\ref{tab:regional-metrics-overall}). However, independent Gaussian outputs still miss coordinated variability across channels; by contrast, all three joint generative heads (flow matching, Gaussian factor, and DDPM) recover both shared noise correlations (NC) and population covariance (Cov MSE), and independently shuffling trials within each channel eliminates NC without changing CRPS, confirming genuine coordination across channels (Appendix Table~\ref{tab:generation-diagnostics}). Among the joint heads, flow matching and Gaussian factor perform best with complementary strengths: explicit factor covariance gives Gaussian factor the closest covariance fit (lowest Cov MSE), whereas nonparametric flow matching achieves the strongest mean alignment (MCP), matching marginal fidelity, and higher Monkey F noise correlation.

\begin{figure*}[!t]
\centering
\includegraphics[width=0.9\textwidth]{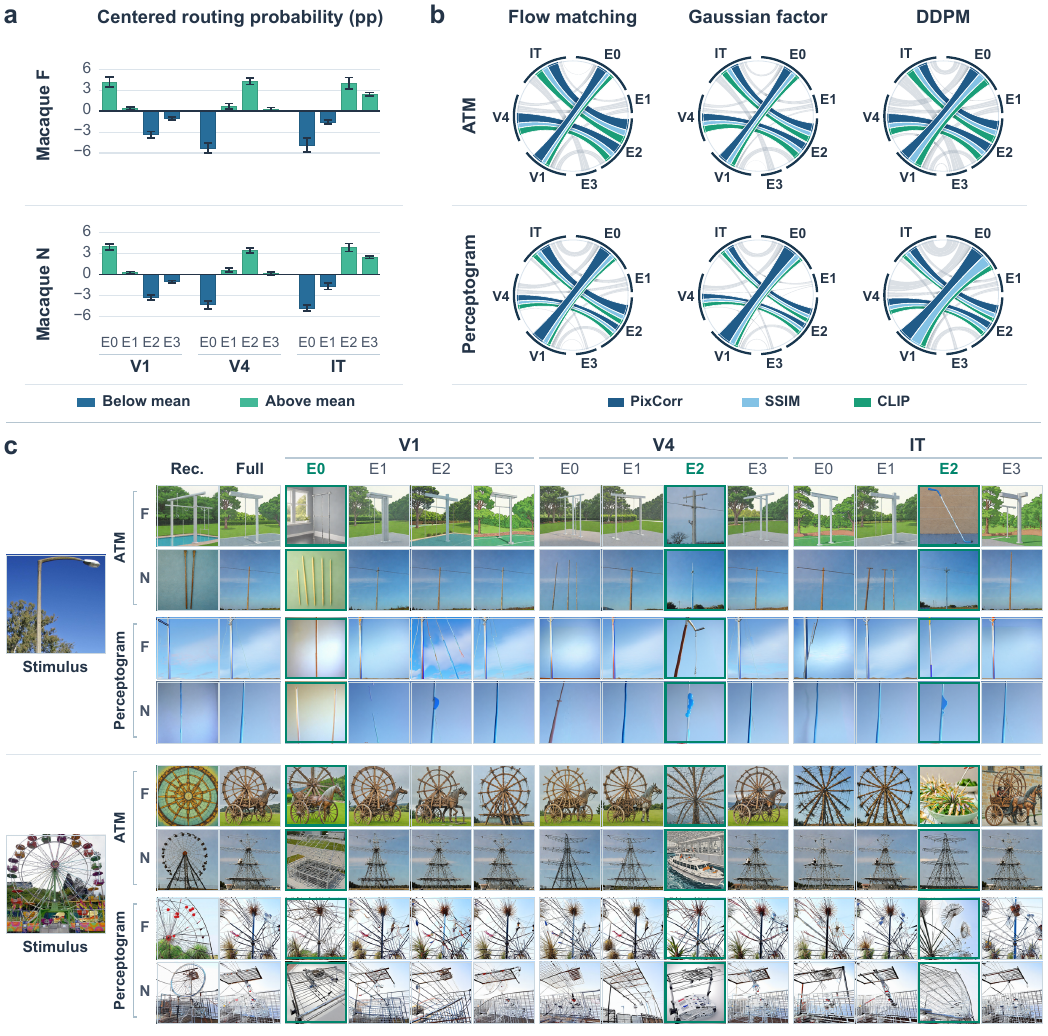}
\caption{\textbf{Expert preferences and route masking in the main model.} (a) Routing probabilities centered across channels per expert, in percentage points (mean $\pm$ SD across independent training runs; Appendix~\ref{app:protocol}). (b) Route masking effects averaged across both monkeys and independent training runs for three generative heads (flow matching, Gaussian factor, and DDPM) and both frozen decoders (ATM and Perceptogram). Ribbon width shows the metrics decrease over testing set in similarity to reconstructions from recorded MUA; colors mark the largest drop per area and metric, and gray shows other drops. (c) Reconstructed examples for both animals using the flow matching head, where Rec. and Full denote reconstructions from recorded and unmasked model means and outlines highlight the dominant routes from~(b).}
\label{fig:region}
\end{figure*}

\paragraph{Downstream decoded image distributions.}
In biological recordings, neural population responses fluctuate substantially across trials due to internal state shifts and variable fixation. Although the visual consequences of these fluctuations are hard to read directly from neural traces, decoding individual trials with frozen image decoders makes them explicit. A faithful generative neural encoder should reproduce this full empirical distribution, including noisy trials and their degraded readouts, rather than collapsing variability into a single deterministic prediction. Figure~\ref{fig:trial-distributions} illustrates this behavior in Monkey N with the frozen ATM decoder. For stimuli such as the hippopotamus and the three examples in the right column, reconstructions from individual trials remain visually consistent for both recorded and generated responses. By contrast, for the boat and mango, recorded trials show pronounced variability and frequent semantic drift, producing tower silhouettes for the boat or biscuit and landscape scenes for the mango. Independent samples from \modelname{} mirror this same mixture of accurate and degraded reconstructions, matching the empirical readout distribution across both stable and variable stimuli.

To quantify this alignment across decoders, we decoded 30 independent samples per stimulus across all 100 test stimuli, both monkeys (F and N), and both frozen decoders (ATM and Perceptogram), and measured the unbiased energy distance in CLIP ViT-L/14 embedding space relative to reconstructions from 30 recorded trials (lower is better; Appendix~\ref{app:qualitative-decoding}). Across all 400 evaluation groups (Appendix Table~\ref{tab:energy-distance}), all three joint generative heads on the \modelname{} backbone reduce energy distance by more than an order of magnitude relative to deterministic baselines: flow matching achieves the lowest overall distance ($0.047$), followed closely by DDPM ($0.054$) and Gaussian factor ($0.056$), compared with $0.779$ for TBE and $1.008$ for Sensorium CNN, with flow matching leading in every monkey and decoder condition. Together, these results show that the \modelname{} backbone recovers both the statistical distribution of neural responses and the distribution of images reconstructed across distinct downstream decoders.
\subsection{Visual Experts and Cortical Areas}

\paragraph{Cortical-area expert preferences and stability.}
Figure~\ref{fig:region}a shows that the main model learns a clear ventral stream hierarchy across the four visual experts in both macaques. V1 relies primarily on early visual features from E0, V4 shifts toward intermediate features in E2 with modest weight on E1 while downweighting E0, and IT favors deeper features in E2 and E3 while suppressing both early ResNet experts (E0 and E1). This cortical specialization is highly reproducible across five independent training seeds, with pairwise channel routing correlations exceeding $0.86$ in Monkey F and $0.89$ in Monkey N and nearly identical area preferences across runs (Appendix~\ref{app:routing-replication}).

\paragraph{Functional impact of route masking.}
To test whether these routing preferences reflect genuine functional reliance rather than redundancy, we masked one visual expert at a time within a single cortical area in each trained generative model and renormalized the remaining weights (Appendix~\ref{app:qualitative-decoding}). We decoded the resulting mean responses across all 100 test stimuli using both frozen ATM and Perceptogram decoders and quantified the drop in PixCorr, SSIM, and CLIP similarity relative to reconstructions from recorded MUA. As shown in Figure~\ref{fig:region}b, the largest degradation consistently falls on the exact dominant routes identified in panel~(a) (E0 in V1, E2 in V4, and E2 in IT) across all three joint generative heads (flow matching, Gaussian factor, and DDPM), both decoders, and all three metrics. When evaluated across both monkeys, every head, decoder, and metric agrees on these same three routes with 95\% confidence intervals strictly above zero (Appendix Table~\ref{tab:route-mask-fn}), and separate evaluations in each animal preserve the same dominant routes across every comparison for flow matching and Gaussian factor and across nearly all comparisons for DDPM. This broad agreement shows that cortical specialization across visual experts is a robust property of the shared population backbone and visual router rather than an artifact of any single generative objective.

The reconstructed images in Figure~\ref{fig:region}c make these complementary cortical roles directly visible. For both the streetlight and Ferris wheel stimuli, masking secondary routes leaves reconstructions closely aligned with the unmasked Full model across animals and decoders. Blocking the dominant routes, however, produces clear and qualitatively distinct failures: masking E0 in V1 disrupts spatial layout, background luminance, and color (washing out the sky behind the streetlight or collapsing the Ferris wheel into a boxy outline), whereas masking E2 in V4 or IT distorts object shape and semantic identity (warping the lamp post or replacing the Ferris wheel with unrelated objects). Together, the progression from reproducible routing preferences~(a) to consistent decoding drops across generative heads~(b) and distinct visual failures~(c) confirms that V1, V4, and IT rely on different visual experts to support complementary aspects of downstream image decoding.

\section{Discussion and Conclusion}
\modelname{} provides a unified neural population backbone for modeling simultaneous V1, V4, and IT MUA from one response per training image. Across two macaques, the backbone surpasses external encoders on mean prediction under its deterministic and strongest generative heads, while joint generation recovers marginal distributions, noise correlations, and population covariance (Tables~\ref{tab:main} and~\ref{tab:marginal-quality}). Beyond neural signal space, validation with frozen image decoders shows that generated responses align with recorded MUA in visual appearance and semantics and reproduce the empirical distribution of decoded images (Appendix Tables~\ref{tab:decoder-metrics} and~\ref{tab:energy-distance}). Among the joint heads, flow matching and Gaussian factor show complementary strengths: explicit factor covariance yields the tightest covariance fit for Gaussian factor, whereas nonparametric flow matching achieves the highest mean accuracy and lowest decoded image energy distance. Together, these results extend earlier distributional population models \citep{bashiri2021flow,shrinivasan2023sampling} to a general backbone spanning multiple primate visual areas.

Learned visual expert preferences also organize reproducibly along the ventral stream across V1, V4, and IT. Route masking confirms that this organization reflects genuine functional specialization across flow matching, Gaussian factor, and DDPM alike, with V1 relying primarily on early features for spatial layout and color while V4 and IT depend on deeper representations for object shape and semantics (Figure~\ref{fig:region}; Appendix~\ref{app:routing-replication}). Seeing the same dominant routes emerge across distinct generative objectives and image decoders indicates that this division of labor is a robust property of the shared population backbone and visual router.

\paragraph{Scientific uses and future directions.}
Adaptive stimulus synthesis reveals neuronal preferences through direct experiments \citep{ponce2019evolving,xiao2020xdream}. Joint population generation can complement these approaches by simulating how candidate stimuli shape both mean responses and coordinated variability across trials before experimental testing. Because our current study evaluates two macaques under controlled fixation with frozen visual encoders, natural next steps include extending evaluation to additional animals, cortical populations, and finer temporal dynamics. Natural viewing offers another promising direction: because visual responses track gaze \citep{xiao2024feature}, incorporating gaze information and fixation alignment into visual conditioning could bring generative neural models closer to everyday vision.

\clearpage
\pdfbookmark[1]{AI Disclosure Statement}{disclosure}
\section*{AI Disclosure Statement}
We used generative AI to critique our hypotheses and experimental designs, help write code and prepare scientific figures, and provide limited assistance in formulating mathematical claims and interpreting results.
We also used these tools to identify and summarize literature and to draft, organize, and edit the manuscript.
The authors developed the hypotheses and designed the experiments.
We tested AI-assisted code, checked reported values against saved outputs and figures against source data, and verified literature suggestions against the original sources.
We take responsibility for the manuscript and all research artifacts.

\pdfbookmark[1]{Impact Statement}{impact}
\section*{Impact Statement}
This study uses previously released macaque recordings and involved no new animal experiments.
Simulated population responses could help researchers prioritize stimuli for future experiments.
The model was evaluated in two animals with channels selected for reliability. Treating its samples as independent biological observations could overstate the evidence for a neural mechanism. Researchers should distinguish simulations from recordings and test predictions on independent data before drawing conclusions about other animals or humans.

\pdfbookmark[1]{References}{references}

\clearpage
\appendix
\onecolumn

\section{Reproducibility and Ethics Details}
\label{app:reproducibility}

Model, hyperparameter, and checkpoint selection use only the class-disjoint validation data; repeated-image responses are used only for reliability-based channel selection and evaluation. Frozen evaluation uses matched response and noise banks, while controls retain the stated splits, checkpoint rules, and evaluation procedure. Appendices~\ref{app:reproducibility}--\ref{app:routing-analysis} report the evaluation, control, and statistical details.

\paragraph{Evaluation settings.}
Frozen evaluation uses seeds 41--45, 100 repeated images, 30 observed
responses, and 30 generated responses. MCP uses the registered antithetic
$15{+}15$ bank, whereas CRPS and variance use 30 independent and identically distributed generated samples (IID30). GT LOO cycles through
all 30 held-out trials and uses the other 29 repetitions of the same
image--channel pair as the empirical forecast in each fold.

\paragraph{Frozen controls.}
The identical-mean, dependence, and area-specific route-masking controls use frozen outputs or
checkpoints from the main models. Figure~\ref{fig:region}(a) aggregates validation-selected
main flow-matching checkpoints across seeds 41--45 for each animal. To verify that cortical
organization does not require area supervision, Appendix Figure~\ref{fig:region-multiseed}
evaluates region-blind checkpoints trained with seeds 42--44 alongside their matched main
checkpoints on the same 100-image evaluation set. In the region-blind configuration,
neither the model nor the loss consumes true area labels, the loss averages over
the batch and all channels, and recorded V1/V4/IT labels are joined only after
frozen routing inference.

\paragraph{Ethics and scope.}
TVSD consists of previously released non-human-primate recordings; this work
introduces no new animal experiments.

\section{Experimental Details}
\label{app:protocol}

\paragraph{Dataset construction.}
TVSD contains trial-level MUA responses from Monkeys F and N to 22,248 images
presented once and 100 images repeated 30 times \citep{papale2025tvsd}. We
remove all single-presentation images whose THINGS classes overlap with the
repeated set \citep{hebart2019things}, leaving 21,048 images. We split these by
class into 18,948 training images from 1,579 classes and 2,100 validation images
from 175 classes; neither split overlaps the repeated classes. Only the test set
contains repeated trials. Its repeated responses are used for reliability-based
channel selection and evaluation, but not for model fitting, hyperparameter
selection, or checkpoint selection.

\paragraph{Response preprocessing and normalization.}
Intracortical MUA measures local population activity at high temporal resolution, complementing the coarser spatial localization of electroencephalography (EEG) and magnetoencephalography (MEG) and the temporally indirect hemodynamic signal of fMRI \citep{logothetis2001neurophysiological,lopesdasilva2013eeg,papale2025tvsd}.
MUA is averaged within area-specific post-stimulus windows: 25--125 ms for
V1, 50--150 ms for V4, and 75--175 ms for IT. For each recording day and
channel, the mean and standard deviation are estimated from the combined
training and validation responses and used to z-score the training, validation,
and repeated test responses. The model reads these stored values directly and
applies no additional response normalization. Reliability is computed after
this scaling, and
channels with reliability greater than .3 are retained, yielding 606 channels
for Monkey F (333/136/137 in V1/V4/IT) and 722 for Monkey N (383/198/141).

\paragraph{Image preprocessing.}
Images are resized to $224 \times 224$ and normalized with the ImageNet channel
means and standard deviations expected by the frozen visual backbones.

\paragraph{Hyperparameter selection and optimization.}
The class-disjoint validation split is the only data used for model and
hyperparameter selection. A prespecified three-seed grid selects peak learning
rate $5\times10^{-4}$ and batch size 64 by validation mean squared error (MSE) before seeds 41--45
and the full comparison matrix are launched. The response model has width 256,
four attention heads, one response block, and dropout .05. We optimize with
AdamW using a 5\% linear warmup followed by cosine decay. Checkpoint selection,
image splits, and training settings then remain unchanged across all main models
and controls; repeated-image responses are not used for selection.

\paragraph{Visual source controls.}
Single-source controls retain only one of E0, E1, E2, or E3. All-ResNet and all-DINO controls instead replace the
heterogeneous source set with four depths from one backbone family. These
controls retain the fixed data splits, optimization procedure, checkpoint rule,
and evaluation procedure.

\paragraph{Routing control.}
Channel (C) retains channel-specific expert mixtures without the image routing
term; its response backbone and training settings otherwise match \modelname{}.

\paragraph{Area information and loss controls.}
The no-region-embedding control is a one-factor ablation that removes only the
region vector from the response-token sum. It retains channel embeddings, the
factorized router, source experts, splits, optimizer, checkpoint rule,
area-balanced loss, and evaluation noise banks. The region-embedding parameter
remains in the checkpoint only for key compatibility and is absent from the
forward graph. An additional loss-only control retains the complete forward
graph, including the cortical-area embedding and all routing inputs, and
replaces the equally weighted mean of the V1, V4, and IT MSEs with an MSE
averaged over the batch and all selected channels. It is evaluated on matched
seeds 42--43 in both animals.

\begin{figure}[!htbp]
\centering
\includegraphics[width=.96\textwidth]{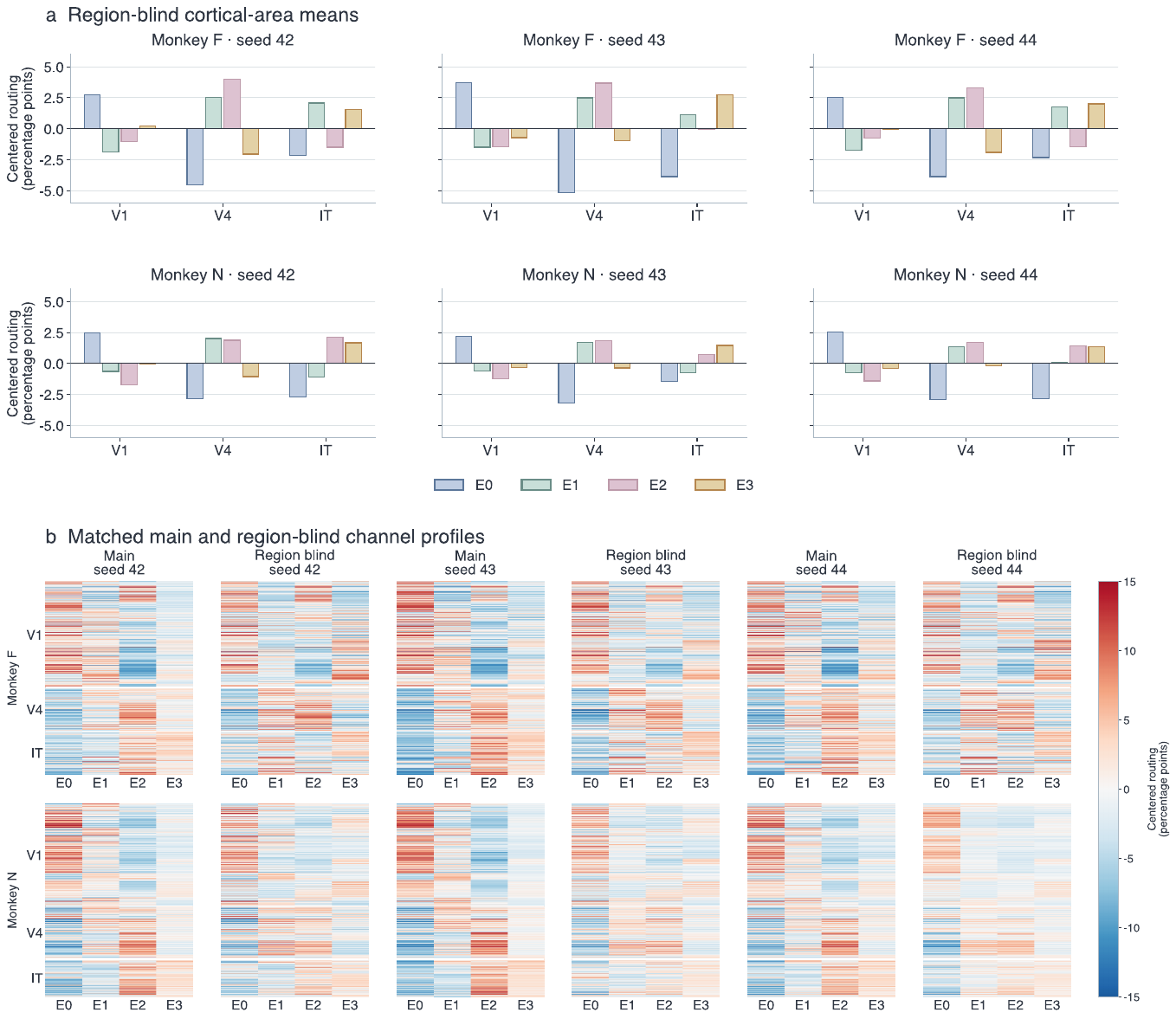}
\caption{\textbf{Cortical routing across seeds 42--44.}
(a) Region blind area means, with Monkey F above N. Each source is centered
across channels before area averaging. (b) Matched main and region
blind channel profiles, grouped by V1, V4, and IT in fixed within-area order.
E0/E1 are ResNet-18 conv1/layer2; E2/E3 are DINOv2 blocks 5/11. Values are
percentage points; panel (b) shares a $\pm15$ scale. Region blind models
exclude area labels from the model and loss and retain the original
area-specific response windows.}
\label{fig:region-multiseed}
\end{figure}

Appendix Figure~\ref{fig:region-multiseed} evaluates a separate region-blind control trained with seeds 42--44. This
control removes the region vector and all other brain-region structural inputs
and replaces the area-balanced loss with a mean over the batch and all channels.
Area labels are used only to group channels when analyzing the frozen routing weights.

\paragraph{Mean prediction baselines.}
Table~\ref{tab:main} additionally includes ridge readouts on 512 grayscale PCA
components and on final DINOv2 and CLIP embeddings, together with a four-layer
Sensorium-style CNN using a full Gaussian readout. Ridge strengths and neural
checkpoints are selected on the class-disjoint validation split; test responses
are used only for reliability-based channel selection and frozen evaluation.
The TBE-style fMRI transformer
\citep{adeli2025transformer} is ported to each animal as a deterministic-output
reference under the same split and validation-only checkpoint rule.
Table~\ref{tab:main} reports mean-response prediction for its runs with seeds 42
and 43 in both animals.

\paragraph{Diffusion head.}
The DDPM head uses a 1,000-step
epsilon-prediction objective~\citep{ho2020denoising}. Its linear noise schedule
runs from $\beta_1=10^{-4}$ to $\beta_T=.005$, and training uses batch size 64
and learning rate $5\times10^{-4}$. At evaluation, it uses deterministic
DDIM sampling~\citep{song2021denoising} with $\eta=0$ and 50 steps.

Full model and regional scores appear in Appendix~\ref{app:regional-metrics},
including the matched-seed comparison in Table~\ref{tab:distribution-paired}.
Variance and correlation-error diagnostics are in
Table~\ref{tab:generation-diagnostics}. The DDPM head retains the hybrid
visual source bank, dense visual expert router, response width, and frozen
backbones, with the same IID30 evaluation noise bank as the flow-matching head.

\paragraph{Evaluation metrics.} Let \(I\) be the number of images and \(\mathcal C\) the set of \(C=|\mathcal C|\) evaluated channels. For image \(i\) and channel \(c\), \(\hat y_{i,c}^{(k)}\) and \(y_{i,c}^{(m)}\) denote generated sample \(k\) and recorded trial \(m\), with \(K\) and \(M\) samples per image. Stochastic models use antithetic \(15{+}15\) sample means for MCP and 30 independent draws (IID30) for distribution metrics.

\paragraph{Mean response alignment (MCP).} MCP correlates generated and recorded means across images within each channel, then averages the correlations:
\begin{equation}
\mcp =
\frac{1}{C}\sum_{c\in\mathcal C}
\operatorname{corr}_{i}\!\left(
\frac{1}{K}\sum_{k=1}^{K}\hat y_{i,c}^{(k)},
\frac{1}{M}\sum_{m=1}^{M}y_{i,c}^{(m)}
\right).
\label{eq:mcp}
\end{equation}
We pair 15 Gaussian initial states with their negatives to reduce Monte Carlo error in the generated mean. Higher MCP indicates closer agreement in the stimulus tuning of mean responses.

\paragraph{Marginal response distributions (CRPS).} We evaluate the full marginal distribution for each image and channel, including its location, spread, and shape. The continuous ranked probability score compares generated samples with recorded trials:
\begin{equation}
\begin{aligned}
\operatorname{CRPS}_{i,c}&=
\frac{1}{KM}\sum_{k,m}
\left|\hat y_{i,c}^{(k)}-y_{i,c}^{(m)}\right|
\\ &\quad -\frac{1}{2K^2}\sum_{k,k'}
\left|\hat y_{i,c}^{(k)}-\hat y_{i,c}^{(k')}\right|.
\end{aligned}
\label{eq:crps}
\end{equation}
The first term measures distance to recorded responses, and the second accounts for predictive spread. We average over images and channels; lower is better.

\paragraph{Normalized population dependence (NC).} For each image, we subtract the trial mean and compute unbiased covariance matrices \(\Sigma_i\) and \(\hat\Sigma_i\) for recorded and generated responses, with denominators \(M-1\) and \(K-1\). Their image averages are \(\bar\Sigma=I^{-1}\sum_i\Sigma_i\) and \(\hat{\bar\Sigma}=I^{-1}\sum_i\hat\Sigma_i\). We convert these average covariances to correlation matrices, then compare their off-diagonal entries:
\begin{equation}
\begin{gathered}
\rho_{cc'} = \frac{\bar\Sigma_{cc'}}{\sqrt{\bar\Sigma_{cc}\bar\Sigma_{c'c'}}},
\quad\hat\rho_{cc'} = \frac{\hat{\bar\Sigma}_{cc'}}{\sqrt{\hat{\bar\Sigma}_{cc}\hat{\bar\Sigma}_{c'c'}}},\\
S_{\mathrm{NC}} = \operatorname{corr}_{c<c'}\!\left(\hat\rho_{cc'},\rho_{cc'}\right).
\end{gathered}
\label{eq:noise-correlation}
\end{equation}
Higher similarity indicates closer agreement in which channel pairs share stronger or weaker fluctuations. Point predictions have zero trial covariance and undefined NC.

\paragraph{Unbiased cross-channel covariance MSE estimator.}
To estimate the cross-channel covariance MSE in Eq.~\ref{eq:cov-mse} without finite-sample variance bias from $M=K=30$ trials per image, we partition the 30 recorded and 30 generated trials into $S=20$ fixed 15/15 splits. For split $s$ and half $h\in\{A,B\}$, let $\bar\Sigma^{(s,h)}$ and $\hat{\bar\Sigma}^{(s,h)}$ denote the image-averaged unbiased half-sample channel covariance matrices (centered within each half and divided by $15-1$). Writing the half-sample error for channel pair $c<c'$ as $\Delta_{cc'}^{(s,h)}=\hat{\bar\Sigma}_{cc'}^{(s,h)}-\bar\Sigma_{cc'}^{(s,h)}$, the split-half estimator averages the cross-product over all $P=C(C-1)/2$ pairs and $S$ splits:
\begin{equation}
\widehat{\operatorname{MSE}}_{\mathrm{Cov}}
=\frac{1}{SP}\sum_{s=1}^{S}\sum_{c<c'}
\Delta_{cc'}^{(s,A)}\Delta_{cc'}^{(s,B)}.
\label{eq:cov-mse-split}
\end{equation}
Because estimation errors are zero-mean and independent across disjoint halves $A$ and $B$, this cross-product is unbiased in expectation for the squared error between the true generated and recorded image-averaged cross-channel covariances. Overall scores include cross-area channel pairs, whereas regional scores use within-area pairs; aggregation details appear in Appendix~\ref{app:regional-metrics}.

\paragraph{Marginal distribution metrics.}
CRPS uses 30 independent generated responses and all 30 recorded repetitions in
the empirical plug-in statistic of Eq.~\ref{eq:crps}. For seed $s$ and region
$r$, the average variance ratio is
\begin{equation}
R_{\mathrm{var}}^{(s,r)}=
\frac{\operatorname{mean}_{(i,c)\in r}
\widehat{\operatorname{Var}}_{k}(\hat y_{i,c}^{(k)})}
{\operatorname{mean}_{(i,c)\in r}
\widehat{\operatorname{Var}}_{m}(y_{i,c}^{(m)})}.
\label{eq:variance-ratio}
\end{equation}
Here, a value of one is ideal, and both variances are unbiased sample estimates
from the IID30 generations and recorded repetitions. For both CRPS and the
variance ratio, we first average over images and channels in the requested
region, compute the result separately for each seed, and report the five-seed
mean and sample standard deviation.

\paragraph{CRPS controls and references.}
The mean-collapse control replaces each image--channel ensemble with a point
mass at the mean of the same 30 samples. It therefore preserves the predicted
mean exactly, and its CRPS reduces to the mean absolute error against the 30
recorded responses.

For the GT LOO reference, each recorded trial is held out in turn and scored
using Eq.~\ref{eq:crps} against the other 29 repetitions. We average over the
30 held-out folds and then over images and channels using the same regional
aggregation as model CRPS. GT LOO is a fixed, data-derived reference based on
recorded repetitions of each evaluated image, with one value per animal and
region. Using full-precision, overall channel-weighted aggregates, we summarize
the model's position between the two references as
\begin{equation}
G=\frac{C_{\mathrm{collapse}}-C_{\mathrm{model}}}
{C_{\mathrm{collapse}}-C_{\mathrm{LOO}}}.
\label{eq:crps-gap-closure}
\end{equation}
Here, $C_{\mathrm{model}}$ and $C_{\mathrm{collapse}}$ are five-seed means,
whereas $C_{\mathrm{LOO}}$ is the fixed recorded-repeat value.

The primary model evaluation uses 30 forecast samples, whereas LOO uses 29.
To match ensemble sizes, let $L_{\mathrm{fair}}$ be half the mean absolute difference
over distinct recorded-trial pairs within each image--channel pair, followed by
the same overall aggregation. The corresponding finite-ensemble plug-in
references are $L_{V,29}=30L_{\mathrm{fair}}/29$ and
$L_{V,30}=31L_{\mathrm{fair}}/30$; the latter is the expected, bias-matched
reference for an independent 30-member forecast. Replacing
$C_{\mathrm{LOO}}$ with $L_{V,30}$ changes the overall reference CRPS by less
than $4.3\times10^{-4}$ and $G$ by at most $.0015$.

\paragraph{Population dependence metrics.}
We subtract each image--channel's 30-trial mean and pool the residuals across
the 100 repeated images. Noise correlation is the cross-channel Pearson
correlation matrix of these pooled residuals. We report the Pearson similarity
and mean absolute error between the upper triangles of the recorded and
generated matrices,
$E_{\mathrm{NC}}=\operatorname{mean}_{c<c'}
|\widehat R_{c,c'}-R_{c,c'}|$. The channel-wise trial-shuffle control
independently permutes trial indices within every image--channel pair. It
preserves the 30 generated values of every empirical marginal, including its
CRPS and variance, while removing trial alignment across channels.

\paragraph{Routing visualization.}
Effective four-source probabilities are averaged over the same 100 images for each checkpoint. Within each animal, model, and seed, the all-channel mean for each source is subtracted from each channel's probability and the difference is expressed in percentage points. Channels are grouped by cortical area only after route extraction. Figure~\ref{fig:region}(a) averages the main flow-matching profiles within each area and then across seeds 41--45; capped error bars show the sample standard deviation across these five training seeds. Appendix Figure~\ref{fig:region-multiseed}(a) shows the individual-seed area means for the region-blind control (seeds 42--44), and panel (b) shows all source-centered channel profiles for the matched main and region-blind models. Channel order and source identities are fixed across seeds without expert permutation.

\paragraph{Routing statistics.}
Let \(p_{c,e}=100^{-1}\sum_{i=1}^{100}\pi_{i,c,e}\) be channel \(c\)'s mean probability for expert \(e\) over the 100 test images. To compare channel routing profiles across models, we apply the within-channel centered log-ratio (CLR) transform \(z_{c,e}=\log\tilde p_{c,e}-\frac{1}{4}\sum_{j=0}^{3}\log\tilde p_{c,j}\), where \(\tilde p_{c,e}=\max(p_{c,e},10^{-12})\). This expresses each expert probability relative to the geometric mean for that channel. We concatenate each channel's four values in a fixed channel order to form a length \(4C\) vector and correlate these vectors between models. Higher correlation indicates greater agreement in these CLR profiles, which retain both population-wide expert preferences and channel-specific deviations. Across-channel source centering is used for the visualizations in Figure~\ref{fig:region}(a) and Appendix Figure~\ref{fig:region-multiseed}(b), as well as the cross-seed channel and area-mean correlations reported in Section~\ref{sec:results} and Appendix~\ref{app:routing-analysis}.

For cortical-area organization, let $\vw_c=\vp_c^{(s)}$ denote channel $c$'s
untransformed probability profile for training seed $s$. We compute multivariate area variance separately for each seed:
\begin{equation}
R^2_{\mathrm{area}}=
\frac{\sum_a n_a\lVert\bar{\vw}_a-\bar{\vw}\rVert_2^2}
{\sum_c\lVert\vw_c-\bar{\vw}\rVert_2^2}.
\end{equation}

\section{Architecture Details}
\label{app:architecture}

\paragraph{Visual token banks.}
ResNet feature maps receive learned two-dimensional positions and DINOv2
patch tokens retain their token order. Each source has an independent
projection and cross-attention module.

\paragraph{Visual expert routing.}
The channel router is a directly indexed $C\times4$ parameter table. The image
router pools visual tokens and returns four image logits. ``Dense
visual expert routing'' refers specifically to evaluating and mixing all four
source-specific cross-attention experts described in Section~\ref{sec:router}; this is
the router analyzed in the paper.

\paragraph{Response backbone and FFN MoE.}
The response backbone contains global self-attention, the dense four-source
visual mixture, and a feed-forward mixture with six routed FFN experts, top-2
selection, and one always-active shared FFN. This internal FFN MoE supplies
capacity, is fixed across all visual-source comparisons, and is distinct from
visual expert routing. Its auxiliary loss-free bias is updated from accumulated
expert-selection counts and affects top-2 selection, but not mixture weights or
the training objective.

\paragraph{Training, control, and sampling.}
The response backbone and routers are trained from scratch; only the ResNet-18
and DINOv2 visual backbones are pretrained and frozen. In the five-seed
embedding-only control, response-token construction skips the region-embedding
addition; the factorized channel--image routing rule is unchanged and never
reads the stored region-index buffer. Sampling uses a 50-step Heun solver.

At inference, we integrate the learned velocity field backward in time. We use $\vs_k$ to denote the numerical sampling trajectory, distinguishing it from the training state $\vy_t$. Starting from $\vs_0\sim\mathcal N(0,I_C)$ at $t_0=1$, we set $t_k=1-k/50$ and $\Delta t=t_{k+1}-t_k=-1/50$ for $k=0,\ldots,49$. Each Heun step applies the predictor and corrector
\begin{equation}
\begin{aligned}
\widehat{\vs}_{k+1}
&=\vs_k+\Delta t\,v_\theta(\vs_k,t_k,\vx),\\
\vs_{k+1}
&=\vs_k+\frac{\Delta t}{2}\left[
v_\theta(\vs_k,t_k,\vx)+
v_\theta(\widehat{\vs}_{k+1},t_{k+1},\vx)
\right].
\end{aligned}
\label{eq:heun}
\end{equation}

After 50 steps, $\vs_{50}$ is one simultaneous $C$-channel response sample at $t_{50}=0$. Repeating this procedure with independent initial noise produces additional trials. Because the velocity field is predicted jointly across channels using population self-attention, the generated trials can express coordinated variability across V1, V4, and IT.

\clearpage
\section{Full Model and Regional Results}
\label{app:regional-metrics}

This section collects the model comparisons and controls in one set of tables. Table~\ref{tab:distribution-paired} matches training seeds across response formulations; Tables~\ref{tab:regional-metrics-overall}--\ref{tab:regional-metrics-it} report all available runs, first overall and then separately for V1, V4, and IT. The remaining appendices examine distributional diagnostics (Appendix~\ref{app:distribution-diagnostics}), architectural controls (Appendix~\ref{app:architecture-controls}), cortical routing structure (Appendix~\ref{app:routing-analysis}), and qualitative decoding (Appendix~\ref{app:qualitative-decoding}).

\subsection{Evaluation protocol and shared-backbone baselines}
\paragraph{Reporting protocol.} MCP uses antithetic $15{+}15$ means; CRPS, NC, and covariance scores use IID30, except for deterministic predictions and mean collapse. Cov MSE uses the 20 fixed 15/15 splits in Section~\ref{sec:covariance-mse}. Full tables report means $\pm$ sample SD, with training seeds 41--45 for $n=5$, 42--43 for $n=2$, and 42--44 for $n=3$. NC is undefined for point distributions. The original TVSD setting has its own preprocessing and channel set and is reported in a separate block.

\paragraph{Shared backbone.} Det-MSE and Gaussian retain the frozen visual backbones, visual and FFN routing, and channel and area embeddings. The complete response-state and time-projection outputs are zeroed, so prediction depends on the image and channel conditions without observed-response input. Det-MSE maps the conditioned hidden states to a mean head and minimizes area-balanced MSE; its predictions have zero within-image covariance.

\paragraph{Gaussian outputs.} Separate linear heads predict a mean $\mu(x)$ and variance $v(x)=\operatorname{softplus}(a(x))+10^{-6}$ for each channel. The conditionally independent model $p(y\mid x)=\mathcal N(y;\mu(x),\operatorname{diag}v(x))$ minimizes per-channel Gaussian negative log-likelihood, averaged equally across cortical areas. Samples are $\mu(x)+\sqrt{v(x)}\odot\epsilon$ with $\epsilon\sim\mathcal N(0,I)$, using the same evaluation noise banks as the other models.

\paragraph{Gaussian factor outputs.} Gaussian factor retains the Gaussian backbone and prediction heads and adds a learned loading matrix $L$ shared across images:
\begin{equation}
p(y\mid x)=\mathcal N\!\left(y;\mu(x),LL^\top+\operatorname{diag}v(x)\right),
\qquad L\in\mathbb R^{C\times r},
\end{equation}
where $r$ is the factor rank. We minimize the full joint Gaussian negative log-likelihood divided by $C$, without area weighting.

\paragraph{Matched comparison.} Table~\ref{tab:distribution-paired} uses seeds 42--43 for every model and all four evaluation metrics. Table~\ref{tab:marginal-quality} summarizes all available runs for the five heads, with five seeds for FM and DDPM and two for Det-MSE, Gaussian, and Gaussian factor. DDPM denotes DDPM training with DDIM-50 sampling; FM denotes the default rectified flow head on the \modelname{} backbone with channel and image routing.

\begin{table}[!htbp]
\caption{\textbf{Matched-seed model comparison.} All models use training seeds 42--43. MCP uses antithetic means; distribution scores use IID30, except for deterministic predictions. Entries are means, with Cov MSE in units of $10^{-3}$. Bold marks the best model mean. GT LOO is the recorded-trial CRPS reference defined in Appendix~\ref{app:protocol}.}
\label{tab:distribution-paired}
\centering
\footnotesize
\renewcommand{\arraystretch}{1.10}
\setlength{\tabcolsep}{3pt}
\begin{tabular*}{\textwidth}{@{\extracolsep{\fill}}lrrrr@{\hspace{12pt}}rrrr@{}}
\toprule
& \multicolumn{4}{c}{\textbf{Monkey F}} & \multicolumn{4}{c}{\textbf{Monkey N}}\\
\cmidrule(lr){2-5}\cmidrule(lr){6-9}
Model & MCP$\uparrow$ & CRPS$\downarrow$ & NC$\uparrow$ & Cov MSE$\downarrow$ & MCP$\uparrow$ & CRPS$\downarrow$ & NC$\uparrow$ & Cov MSE$\downarrow$\\
\midrule
Det-MSE & $.860$ & $.5982$ & --- & $2.3828$ & $.865$ & $.5625$ & --- & $2.9161$\\
Gaussian & $.853$ & $.4434$ & $.0002$ & $2.3856$ & $.871$ & $.4102$ & $-.0006$ & $2.9164$\\
Gaussian factor & $.871$ & $.4334$ & $.7728$ & $\mathbf{0.4074}$ & $.887$ & $.3998$ & $\mathbf{.7778}$ & $\mathbf{0.4917}$\\
DDPM & $.835$ & $.4608$ & $.7712$ & $1.0120$ & $.830$ & $.4525$ & $.7331$ & $1.5428$\\
\textbf{FM (ours)} & $\mathbf{.872}$ & $\mathbf{.4287}$ & $\mathbf{.8125}$ & $0.6154$ & $\mathbf{.893}$ & $\mathbf{.3986}$ & $.7655$ & $0.9770$\\
\midrule
GT LOO & --- & $.380$ & --- & --- & --- & $.342$ & --- & ---\\
\bottomrule
\end{tabular*}
\end{table}
\clearpage

\subsection{Overall results}
\begin{table}[!htbp]
\caption{\textbf{Full model and control results: Overall.} All retained channels, including cross-area channel pairs. Entries are means $\pm$ sample SD; $n$ is the number of training seeds. MCP uses antithetic means; distribution metrics use IID30. Cov MSE is in units of $10^{-3}$.}
\label{tab:regional-metrics-overall}
\centering
\footnotesize
\renewcommand{\arraystretch}{1.02}
\setlength{\tabcolsep}{2.5pt}
\begin{tabular*}{\textwidth}{@{\extracolsep{\fill}}llcrrrr@{}}
\toprule
Model / control & Monkey & $n$ & MCP $\uparrow$ & CRPS $\downarrow$ & NC $\uparrow$ & Cov MSE $\downarrow$\\
\midrule
\multicolumn{7}{l}{\emph{Response formulation}}\\
Det-MSE & F & 2 & $.860\!\pm\! .000$ & $.598\!\pm\! .003$ & --- & $2.383\!\pm\! 0.000$\\
Det-MSE & N & 2 & $.865\!\pm\! .002$ & $.562\!\pm\! .001$ & --- & $2.916\!\pm\! 0.000$\\
Gaussian & F & 2 & $.853\!\pm\! .003$ & $.443\!\pm\! .001$ & $.000\!\pm\! .000$ & $2.386\!\pm\! 0.000$\\
Gaussian & N & 2 & $.871\!\pm\! .004$ & $.410\!\pm\! .003$ & $-.001\!\pm\! .001$ & $2.916\!\pm\! 0.000$\\
Gaussian factor & F & 2 & $.871\!\pm\! .001$ & $.433\!\pm\! .001$ & $.773\!\pm\! .009$ & $0.407\!\pm\! 0.015$\\
Gaussian factor & N & 2 & $.887\!\pm\! .005$ & $.400\!\pm\! .000$ & $.778\!\pm\! .008$ & $0.492\!\pm\! 0.001$\\
DDPM & F & 5 & $.833\!\pm\! .013$ & $.462\!\pm\! .005$ & $.770\!\pm\! .015$ & $1.011\!\pm\! 0.046$\\
DDPM & N & 5 & $.828\!\pm\! .003$ & $.454\!\pm\! .002$ & $.728\!\pm\! .006$ & $1.550\!\pm\! 0.052$\\
Flow Matching & F & 5 & $.871\!\pm\! .003$ & $.434\!\pm\! .006$ & $.814\!\pm\! .009$ & $0.598\!\pm\! 0.065$\\
Flow Matching & N & 5 & $.892\!\pm\! .003$ & $.400\!\pm\! .001$ & $.775\!\pm\! .017$ & $0.955\!\pm\! 0.068$\\
\midrule
\multicolumn{7}{l}{\emph{Visual routing, area inputs, and FFN capacity}}\\
Channel (C) & F & 2 & $.875\!\pm\! .003$ & $.429\!\pm\! .001$ & $.828\!\pm\! .010$ & $0.565\!\pm\! 0.144$\\
Channel (C) & N & 2 & $.889\!\pm\! .003$ & $.401\!\pm\! .002$ & $.752\!\pm\! .001$ & $1.022\!\pm\! 0.008$\\
Shared FFN & F & 2 & $.870\!\pm\! .004$ & $.434\!\pm\! .001$ & $.803\!\pm\! .008$ & $0.613\!\pm\! 0.095$\\
Shared FFN & N & 2 & $.891\!\pm\! .000$ & $.399\!\pm\! .000$ & $.766\!\pm\! .006$ & $0.917\!\pm\! 0.194$\\
large dense FFN & F & 2 & $.869\!\pm\! .001$ & $.434\!\pm\! .003$ & $.815\!\pm\! .022$ & $0.602\!\pm\! 0.040$\\
large dense FFN & N & 2 & $.893\!\pm\! .001$ & $.400\!\pm\! .002$ & $.771\!\pm\! .009$ & $1.042\!\pm\! 0.110$\\
No area embedding & F & 5 & $.872\!\pm\! .002$ & $.431\!\pm\! .001$ & $.817\!\pm\! .010$ & $0.639\!\pm\! 0.126$\\
No area embedding & N & 5 & $.885\!\pm\! .006$ & $.404\!\pm\! .004$ & $.777\!\pm\! .022$ & $0.971\!\pm\! 0.244$\\
All-channel mean loss & F & 2 & $.867\!\pm\! .004$ & $.432\!\pm\! .002$ & $.804\!\pm\! .007$ & $0.851\!\pm\! 0.023$\\
All-channel mean loss & N & 2 & $.884\!\pm\! .003$ & $.403\!\pm\! .004$ & $.749\!\pm\! .009$ & $1.283\!\pm\! 0.081$\\
Region blind & F & 3 & $.873\!\pm\! .003$ & $.432\!\pm\! .003$ & $.815\!\pm\! .004$ & $0.685\!\pm\! 0.078$\\
Region blind & N & 3 & $.889\!\pm\! .002$ & $.399\!\pm\! .002$ & $.761\!\pm\! .022$ & $1.287\!\pm\! 0.110$\\
\midrule
\multicolumn{7}{l}{\emph{Visual source bank}}\\
All ResNet & F & 5 & $.862\!\pm\! .002$ & $.435\!\pm\! .001$ & $.823\!\pm\! .011$ & $0.605\!\pm\! 0.096$\\
All ResNet & N & 5 & $.889\!\pm\! .005$ & $.399\!\pm\! .004$ & $.780\!\pm\! .011$ & $0.925\!\pm\! 0.152$\\
All DINO & F & 5 & $.863\!\pm\! .002$ & $.437\!\pm\! .003$ & $.775\!\pm\! .022$ & $0.826\!\pm\! 0.122$\\
All DINO & N & 5 & $.884\!\pm\! .005$ & $.404\!\pm\! .007$ & $.754\!\pm\! .025$ & $1.083\!\pm\! 0.232$\\
Single source E0 & F & 5 & $.838\!\pm\! .001$ & $.435\!\pm\! .001$ & $.860\!\pm\! .003$ & $0.305\!\pm\! 0.016$\\
Single source E0 & N & 5 & $.860\!\pm\! .002$ & $.407\!\pm\! .001$ & $.808\!\pm\! .007$ & $0.552\!\pm\! 0.035$\\
Single source E1 & F & 5 & $.848\!\pm\! .003$ & $.440\!\pm\! .002$ & $.843\!\pm\! .008$ & $0.366\!\pm\! 0.060$\\
Single source E1 & N & 5 & $.880\!\pm\! .002$ & $.403\!\pm\! .001$ & $.823\!\pm\! .012$ & $0.436\!\pm\! 0.128$\\
Single source E2 & F & 5 & $.857\!\pm\! .003$ & $.437\!\pm\! .002$ & $.833\!\pm\! .013$ & $0.450\!\pm\! 0.089$\\
Single source E2 & N & 5 & $.884\!\pm\! .003$ & $.403\!\pm\! .002$ & $.800\!\pm\! .013$ & $0.649\!\pm\! 0.097$\\
Single source E3 & F & 5 & $.696\!\pm\! .004$ & $.490\!\pm\! .003$ & $.765\!\pm\! .006$ & $0.596\!\pm\! 0.036$\\
Single source E3 & N & 5 & $.718\!\pm\! .003$ & $.469\!\pm\! .003$ & $.691\!\pm\! .021$ & $0.923\!\pm\! 0.147$\\
\midrule
\multicolumn{7}{l}{\emph{Distribution control}}\\
Mean collapse & F & 5 & $.871\!\pm\! .003$ & $.605\!\pm\! .011$ & --- & $2.383\!\pm\! 0.000$\\
Mean collapse & N & 5 & $.892\!\pm\! .003$ & $.553\!\pm\! .003$ & --- & $2.916\!\pm\! 0.000$\\
\midrule
\multicolumn{7}{l}{\emph{Separate TVSD data setting}}\\
Flow Matching [TVSD] & F & 2 & $.871\!\pm\! .002$ & $.197\!\pm\! .000$ & $.805\!\pm\! .001$ & $0.035\!\pm\! 0.003$\\
Flow Matching [TVSD] & N & 2 & $.894\!\pm\! .001$ & $.181\!\pm\! .000$ & $.761\!\pm\! .015$ & $0.042\!\pm\! 0.000$\\
\bottomrule
\end{tabular*}
\end{table}
\clearpage

\subsection{V1 results}
\begin{table}[!htbp]
\caption{\textbf{Full model and control results: V1.} Only V1 channels and within-area channel pairs. Entries are means $\pm$ sample SD; $n$ is the number of training seeds. MCP uses antithetic means; distribution metrics use IID30. Cov MSE is in units of $10^{-3}$.}
\label{tab:regional-metrics-v1}
\centering
\footnotesize
\renewcommand{\arraystretch}{1.02}
\setlength{\tabcolsep}{2.5pt}
\begin{tabular*}{\textwidth}{@{\extracolsep{\fill}}llcrrrr@{}}
\toprule
Model / control & Monkey & $n$ & MCP $\uparrow$ & CRPS $\downarrow$ & NC $\uparrow$ & Cov MSE $\downarrow$\\
\midrule
\multicolumn{7}{l}{\emph{Response formulation}}\\
Det-MSE & F & 2 & $.903\!\pm\! .003$ & $.572\!\pm\! .002$ & --- & $3.779\!\pm\! 0.000$\\
Det-MSE & N & 2 & $.897\!\pm\! .002$ & $.532\!\pm\! .003$ & --- & $4.179\!\pm\! 0.000$\\
Gaussian & F & 2 & $.897\!\pm\! .001$ & $.425\!\pm\! .001$ & $.006\!\pm\! .000$ & $3.776\!\pm\! 0.000$\\
Gaussian & N & 2 & $.900\!\pm\! .006$ & $.390\!\pm\! .005$ & $.005\!\pm\! .001$ & $4.179\!\pm\! 0.000$\\
Gaussian factor & F & 2 & $.920\!\pm\! .002$ & $.414\!\pm\! .002$ & $.829\!\pm\! .016$ & $0.634\!\pm\! 0.001$\\
Gaussian factor & N & 2 & $.921\!\pm\! .005$ & $.377\!\pm\! .001$ & $.826\!\pm\! .000$ & $0.526\!\pm\! 0.022$\\
DDPM & F & 5 & $.871\!\pm\! .016$ & $.454\!\pm\! .006$ & $.844\!\pm\! .012$ & $1.330\!\pm\! 0.086$\\
DDPM & N & 5 & $.858\!\pm\! .006$ & $.445\!\pm\! .003$ & $.820\!\pm\! .007$ & $1.790\!\pm\! 0.094$\\
Flow Matching & F & 5 & $.915\!\pm\! .003$ & $.418\!\pm\! .006$ & $.887\!\pm\! .010$ & $0.605\!\pm\! 0.132$\\
Flow Matching & N & 5 & $.922\!\pm\! .003$ & $.381\!\pm\! .002$ & $.874\!\pm\! .011$ & $0.846\!\pm\! 0.126$\\
\midrule
\multicolumn{7}{l}{\emph{Visual routing, area inputs, and FFN capacity}}\\
Channel (C) & F & 2 & $.920\!\pm\! .002$ & $.411\!\pm\! .001$ & $.897\!\pm\! .002$ & $0.588\!\pm\! 0.148$\\
Channel (C) & N & 2 & $.921\!\pm\! .001$ & $.380\!\pm\! .000$ & $.859\!\pm\! .008$ & $0.949\!\pm\! 0.056$\\
Shared FFN & F & 2 & $.917\!\pm\! .003$ & $.416\!\pm\! .001$ & $.881\!\pm\! .012$ & $0.658\!\pm\! 0.094$\\
Shared FFN & N & 2 & $.920\!\pm\! .003$ & $.379\!\pm\! .000$ & $.863\!\pm\! .008$ & $0.790\!\pm\! 0.300$\\
large dense FFN & F & 2 & $.916\!\pm\! .005$ & $.415\!\pm\! .003$ & $.889\!\pm\! .020$ & $0.555\!\pm\! 0.053$\\
large dense FFN & N & 2 & $.925\!\pm\! .000$ & $.382\!\pm\! .004$ & $.869\!\pm\! .009$ & $0.940\!\pm\! 0.165$\\
No area embedding & F & 5 & $.918\!\pm\! .001$ & $.413\!\pm\! .001$ & $.885\!\pm\! .009$ & $0.759\!\pm\! 0.191$\\
No area embedding & N & 5 & $.917\!\pm\! .005$ & $.383\!\pm\! .003$ & $.869\!\pm\! .014$ & $0.903\!\pm\! 0.327$\\
All-channel mean loss & F & 2 & $.908\!\pm\! .001$ & $.417\!\pm\! .003$ & $.875\!\pm\! .000$ & $1.136\!\pm\! 0.049$\\
All-channel mean loss & N & 2 & $.914\!\pm\! .003$ & $.380\!\pm\! .002$ & $.837\!\pm\! .015$ & $1.618\!\pm\! 0.017$\\
Region blind & F & 3 & $.916\!\pm\! .004$ & $.414\!\pm\! .001$ & $.878\!\pm\! .008$ & $0.951\!\pm\! 0.131$\\
Region blind & N & 3 & $.918\!\pm\! .002$ & $.380\!\pm\! .003$ & $.847\!\pm\! .015$ & $1.610\!\pm\! 0.131$\\
\midrule
\multicolumn{7}{l}{\emph{Visual source bank}}\\
All ResNet & F & 5 & $.908\!\pm\! .002$ & $.417\!\pm\! .001$ & $.892\!\pm\! .010$ & $0.662\!\pm\! 0.122$\\
All ResNet & N & 5 & $.923\!\pm\! .003$ & $.378\!\pm\! .004$ & $.878\!\pm\! .005$ & $0.865\!\pm\! 0.181$\\
All DINO & F & 5 & $.901\!\pm\! .002$ & $.421\!\pm\! .000$ & $.861\!\pm\! .018$ & $0.919\!\pm\! 0.181$\\
All DINO & N & 5 & $.915\!\pm\! .005$ & $.385\!\pm\! .007$ & $.858\!\pm\! .018$ & $0.972\!\pm\! 0.360$\\
Single source E0 & F & 5 & $.936\!\pm\! .001$ & $.403\!\pm\! .001$ & $.928\!\pm\! .002$ & $0.240\!\pm\! 0.027$\\
Single source E0 & N & 5 & $.934\!\pm\! .002$ & $.371\!\pm\! .001$ & $.920\!\pm\! .005$ & $0.185\!\pm\! 0.016$\\
Single source E1 & F & 5 & $.894\!\pm\! .003$ & $.423\!\pm\! .002$ & $.894\!\pm\! .008$ & $0.459\!\pm\! 0.073$\\
Single source E1 & N & 5 & $.914\!\pm\! .003$ & $.381\!\pm\! .002$ & $.897\!\pm\! .010$ & $0.423\!\pm\! 0.143$\\
Single source E2 & F & 5 & $.876\!\pm\! .004$ & $.429\!\pm\! .002$ & $.884\!\pm\! .010$ & $0.518\!\pm\! 0.119$\\
Single source E2 & N & 5 & $.897\!\pm\! .003$ & $.390\!\pm\! .002$ & $.866\!\pm\! .010$ & $0.641\!\pm\! 0.156$\\
Single source E3 & F & 5 & $.681\!\pm\! .007$ & $.491\!\pm\! .003$ & $.816\!\pm\! .003$ & $0.945\!\pm\! 0.185$\\
Single source E3 & N & 5 & $.707\!\pm\! .005$ & $.470\!\pm\! .004$ & $.780\!\pm\! .018$ & $1.645\!\pm\! 0.469$\\
\midrule
\multicolumn{7}{l}{\emph{Distribution control}}\\
Mean collapse & F & 5 & $.915\!\pm\! .003$ & $.583\!\pm\! .012$ & --- & $3.779\!\pm\! 0.000$\\
Mean collapse & N & 5 & $.922\!\pm\! .003$ & $.526\!\pm\! .004$ & --- & $4.179\!\pm\! 0.000$\\
\midrule
\multicolumn{7}{l}{\emph{Separate TVSD data setting}}\\
Flow Matching [TVSD] & F & 2 & $.913\!\pm\! .004$ & $.194\!\pm\! .000$ & $.882\!\pm\! .003$ & $0.046\!\pm\! 0.001$\\
Flow Matching [TVSD] & N & 2 & $.923\!\pm\! .001$ & $.171\!\pm\! .000$ & $.850\!\pm\! .012$ & $0.038\!\pm\! 0.002$\\
\bottomrule
\end{tabular*}
\end{table}
\clearpage

\subsection{V4 results}
\begin{table}[!htbp]
\caption{\textbf{Full model and control results: V4.} Only V4 channels and within-area channel pairs. Entries are means $\pm$ sample SD; $n$ is the number of training seeds. MCP uses antithetic means; distribution metrics use IID30. Cov MSE is in units of $10^{-3}$.}
\label{tab:regional-metrics-v4}
\centering
\footnotesize
\renewcommand{\arraystretch}{1.02}
\setlength{\tabcolsep}{2.5pt}
\begin{tabular*}{\textwidth}{@{\extracolsep{\fill}}llcrrrr@{}}
\toprule
Model / control & Monkey & $n$ & MCP $\uparrow$ & CRPS $\downarrow$ & NC $\uparrow$ & Cov MSE $\downarrow$\\
\midrule
\multicolumn{7}{l}{\emph{Response formulation}}\\
Det-MSE & F & 2 & $.835\!\pm\! .001$ & $.593\!\pm\! .003$ & --- & $3.351\!\pm\! 0.000$\\
Det-MSE & N & 2 & $.841\!\pm\! .002$ & $.591\!\pm\! .004$ & --- & $4.765\!\pm\! 0.000$\\
Gaussian & F & 2 & $.832\!\pm\! .003$ & $.439\!\pm\! .002$ & $.000\!\pm\! .003$ & $3.372\!\pm\! 0.001$\\
Gaussian & N & 2 & $.852\!\pm\! .001$ & $.429\!\pm\! .003$ & $-.005\!\pm\! .001$ & $4.770\!\pm\! 0.001$\\
Gaussian factor & F & 2 & $.841\!\pm\! .003$ & $.431\!\pm\! .000$ & $.625\!\pm\! .020$ & $0.671\!\pm\! 0.005$\\
Gaussian factor & N & 2 & $.863\!\pm\! .007$ & $.419\!\pm\! .002$ & $.738\!\pm\! .064$ & $1.060\!\pm\! 0.219$\\
DDPM & F & 5 & $.817\!\pm\! .012$ & $.453\!\pm\! .005$ & $.868\!\pm\! .007$ & $1.080\!\pm\! 0.069$\\
DDPM & N & 5 & $.825\!\pm\! .005$ & $.452\!\pm\! .003$ & $.707\!\pm\! .014$ & $2.298\!\pm\! 0.152$\\
Flow Matching & F & 5 & $.850\!\pm\! .003$ & $.428\!\pm\! .005$ & $.871\!\pm\! .010$ & $0.873\!\pm\! 0.200$\\
Flow Matching & N & 5 & $.875\!\pm\! .004$ & $.415\!\pm\! .003$ & $.743\!\pm\! .018$ & $1.487\!\pm\! 0.248$\\
\midrule
\multicolumn{7}{l}{\emph{Visual routing, area inputs, and FFN capacity}}\\
Channel (C) & F & 2 & $.853\!\pm\! .000$ & $.423\!\pm\! .002$ & $.877\!\pm\! .015$ & $0.808\!\pm\! 0.246$\\
Channel (C) & N & 2 & $.874\!\pm\! .005$ & $.417\!\pm\! .004$ & $.705\!\pm\! .016$ & $1.615\!\pm\! 0.051$\\
Shared FFN & F & 2 & $.850\!\pm\! .002$ & $.430\!\pm\! .002$ & $.872\!\pm\! .010$ & $0.813\!\pm\! 0.143$\\
Shared FFN & N & 2 & $.874\!\pm\! .003$ & $.415\!\pm\! .002$ & $.719\!\pm\! .004$ & $1.539\!\pm\! 0.218$\\
large dense FFN & F & 2 & $.849\!\pm\! .003$ & $.430\!\pm\! .004$ & $.871\!\pm\! .004$ & $0.963\!\pm\! 0.015$\\
large dense FFN & N & 2 & $.875\!\pm\! .000$ & $.416\!\pm\! .003$ & $.723\!\pm\! .005$ & $1.779\!\pm\! 0.171$\\
No area embedding & F & 5 & $.852\!\pm\! .003$ & $.425\!\pm\! .001$ & $.877\!\pm\! .009$ & $0.841\!\pm\! 0.191$\\
No area embedding & N & 5 & $.870\!\pm\! .008$ & $.418\!\pm\! .006$ & $.736\!\pm\! .030$ & $1.640\!\pm\! 0.404$\\
All-channel mean loss & F & 2 & $.848\!\pm\! .004$ & $.424\!\pm\! .000$ & $.869\!\pm\! .004$ & $0.980\!\pm\! 0.048$\\
All-channel mean loss & N & 2 & $.870\!\pm\! .004$ & $.419\!\pm\! .009$ & $.719\!\pm\! .006$ & $1.892\!\pm\! 0.149$\\
Region blind & F & 3 & $.855\!\pm\! .002$ & $.427\!\pm\! .003$ & $.880\!\pm\! .003$ & $0.786\!\pm\! 0.089$\\
Region blind & N & 3 & $.872\!\pm\! .003$ & $.415\!\pm\! .002$ & $.733\!\pm\! .027$ & $1.848\!\pm\! 0.141$\\
\midrule
\multicolumn{7}{l}{\emph{Visual source bank}}\\
All ResNet & F & 5 & $.841\!\pm\! .003$ & $.429\!\pm\! .002$ & $.881\!\pm\! .007$ & $0.810\!\pm\! 0.147$\\
All ResNet & N & 5 & $.871\!\pm\! .005$ & $.415\!\pm\! .004$ & $.738\!\pm\! .019$ & $1.386\!\pm\! 0.297$\\
All DINO & F & 5 & $.844\!\pm\! .003$ & $.433\!\pm\! .003$ & $.854\!\pm\! .011$ & $1.126\!\pm\! 0.169$\\
All DINO & N & 5 & $.867\!\pm\! .004$ & $.419\!\pm\! .004$ & $.705\!\pm\! .028$ & $1.693\!\pm\! 0.349$\\
Single source E0 & F & 5 & $.798\!\pm\! .001$ & $.442\!\pm\! .001$ & $.879\!\pm\! .002$ & $0.658\!\pm\! 0.030$\\
Single source E0 & N & 5 & $.819\!\pm\! .003$ & $.433\!\pm\! .001$ & $.770\!\pm\! .002$ & $0.738\!\pm\! 0.036$\\
Single source E1 & F & 5 & $.839\!\pm\! .003$ & $.431\!\pm\! .003$ & $.897\!\pm\! .003$ & $0.389\!\pm\! 0.051$\\
Single source E1 & N & 5 & $.863\!\pm\! .005$ & $.419\!\pm\! .002$ & $.794\!\pm\! .022$ & $0.579\!\pm\! 0.226$\\
Single source E2 & F & 5 & $.857\!\pm\! .002$ & $.424\!\pm\! .001$ & $.894\!\pm\! .004$ & $0.560\!\pm\! 0.097$\\
Single source E2 & N & 5 & $.882\!\pm\! .003$ & $.414\!\pm\! .004$ & $.788\!\pm\! .013$ & $0.957\!\pm\! 0.085$\\
Single source E3 & F & 5 & $.712\!\pm\! .006$ & $.479\!\pm\! .004$ & $.859\!\pm\! .006$ & $0.795\!\pm\! 0.062$\\
Single source E3 & N & 5 & $.721\!\pm\! .005$ & $.474\!\pm\! .002$ & $.638\!\pm\! .025$ & $1.004\!\pm\! 0.189$\\
\midrule
\multicolumn{7}{l}{\emph{Distribution control}}\\
Mean collapse & F & 5 & $.850\!\pm\! .003$ & $.594\!\pm\! .010$ & --- & $3.351\!\pm\! 0.000$\\
Mean collapse & N & 5 & $.875\!\pm\! .004$ & $.575\!\pm\! .005$ & --- & $4.765\!\pm\! 0.000$\\
\midrule
\multicolumn{7}{l}{\emph{Separate TVSD data setting}}\\
Flow Matching [TVSD] & F & 2 & $.846\!\pm\! .004$ & $.204\!\pm\! .001$ & $.870\!\pm\! .001$ & $0.053\!\pm\! 0.009$\\
Flow Matching [TVSD] & N & 2 & $.877\!\pm\! .001$ & $.185\!\pm\! .001$ & $.732\!\pm\! .026$ & $0.061\!\pm\! 0.002$\\
\bottomrule
\end{tabular*}
\end{table}
\clearpage

\subsection{IT results}
\begin{table}[!htbp]
\caption{\textbf{Full model and control results: IT.} Only IT channels and within-area channel pairs. Entries are means $\pm$ sample SD; $n$ is the number of training seeds. MCP uses antithetic means; distribution metrics use IID30. Cov MSE is in units of $10^{-3}$.}
\label{tab:regional-metrics-it}
\centering
\footnotesize
\renewcommand{\arraystretch}{1.02}
\setlength{\tabcolsep}{2.5pt}
\begin{tabular*}{\textwidth}{@{\extracolsep{\fill}}llcrrrr@{}}
\toprule
Model / control & Monkey & $n$ & MCP $\uparrow$ & CRPS $\downarrow$ & NC $\uparrow$ & Cov MSE $\downarrow$\\
\midrule
\multicolumn{7}{l}{\emph{Response formulation}}\\
Det-MSE & F & 2 & $.780\!\pm\! .007$ & $.667\!\pm\! .004$ & --- & $3.888\!\pm\! 0.000$\\
Det-MSE & N & 2 & $.810\!\pm\! .013$ & $.605\!\pm\! .010$ & --- & $6.709\!\pm\! 0.000$\\
Gaussian & F & 2 & $.765\!\pm\! .008$ & $.492\!\pm\! .001$ & $-.001\!\pm\! .002$ & $3.907\!\pm\! 0.005$\\
Gaussian & N & 2 & $.818\!\pm\! .005$ & $.439\!\pm\! .002$ & $-.002\!\pm\! .002$ & $6.726\!\pm\! 0.004$\\
Gaussian factor & F & 2 & $.784\!\pm\! .000$ & $.484\!\pm\! .002$ & $.553\!\pm\! .036$ & $1.133\!\pm\! 0.077$\\
Gaussian factor & N & 2 & $.829\!\pm\! .002$ & $.435\!\pm\! .003$ & $.692\!\pm\! .002$ & $1.162\!\pm\! 0.045$\\
DDPM & F & 5 & $.758\!\pm\! .010$ & $.490\!\pm\! .003$ & $.841\!\pm\! .007$ & $1.022\!\pm\! 0.087$\\
DDPM & N & 5 & $.751\!\pm\! .008$ & $.481\!\pm\! .004$ & $.865\!\pm\! .006$ & $2.188\!\pm\! 0.245$\\
Flow Matching & F & 5 & $.784\!\pm\! .010$ & $.480\!\pm\! .009$ & $.849\!\pm\! .008$ & $0.774\!\pm\! 0.199$\\
Flow Matching & N & 5 & $.833\!\pm\! .005$ & $.431\!\pm\! .004$ & $.863\!\pm\! .009$ & $1.751\!\pm\! 0.412$\\
\midrule
\multicolumn{7}{l}{\emph{Visual routing, area inputs, and FFN capacity}}\\
Channel (C) & F & 2 & $.787\!\pm\! .010$ & $.480\!\pm\! .001$ & $.857\!\pm\! .017$ & $0.674\!\pm\! 0.302$\\
Channel (C) & N & 2 & $.823\!\pm\! .008$ & $.434\!\pm\! .002$ & $.863\!\pm\! .004$ & $1.626\!\pm\! 0.169$\\
Shared FFN & F & 2 & $.777\!\pm\! .006$ & $.482\!\pm\! .003$ & $.845\!\pm\! .003$ & $0.681\!\pm\! 0.161$\\
Shared FFN & N & 2 & $.835\!\pm\! .001$ & $.429\!\pm\! .001$ & $.860\!\pm\! .002$ & $1.696\!\pm\! 0.522$\\
large dense FFN & F & 2 & $.776\!\pm\! .005$ & $.485\!\pm\! .002$ & $.849\!\pm\! .003$ & $0.837\!\pm\! 0.100$\\
large dense FFN & N & 2 & $.831\!\pm\! .002$ & $.429\!\pm\! .003$ & $.857\!\pm\! .004$ & $2.112\!\pm\! 0.246$\\
No area embedding & F & 5 & $.780\!\pm\! .010$ & $.478\!\pm\! .005$ & $.850\!\pm\! .006$ & $0.822\!\pm\! 0.210$\\
No area embedding & N & 5 & $.818\!\pm\! .014$ & $.440\!\pm\! .007$ & $.861\!\pm\! .016$ & $2.037\!\pm\! 0.657$\\
All-channel mean loss & F & 2 & $.786\!\pm\! .010$ & $.476\!\pm\! .003$ & $.852\!\pm\! .002$ & $0.899\!\pm\! 0.168$\\
All-channel mean loss & N & 2 & $.824\!\pm\! .001$ & $.439\!\pm\! .002$ & $.873\!\pm\! .007$ & $1.564\!\pm\! 0.624$\\
Region blind & F & 3 & $.788\!\pm\! .003$ & $.481\!\pm\! .006$ & $.861\!\pm\! .005$ & $0.634\!\pm\! 0.128$\\
Region blind & N & 3 & $.835\!\pm\! .003$ & $.426\!\pm\! .001$ & $.868\!\pm\! .012$ & $1.810\!\pm\! 0.369$\\
\midrule
\multicolumn{7}{l}{\emph{Visual source bank}}\\
All ResNet & F & 5 & $.772\!\pm\! .009$ & $.482\!\pm\! .005$ & $.859\!\pm\! .005$ & $0.671\!\pm\! 0.136$\\
All ResNet & N & 5 & $.823\!\pm\! .012$ & $.433\!\pm\! .009$ & $.865\!\pm\! .007$ & $1.395\!\pm\! 0.442$\\
All DINO & F & 5 & $.788\!\pm\! .005$ & $.482\!\pm\! .010$ & $.824\!\pm\! .009$ & $1.056\!\pm\! 0.119$\\
All DINO & N & 5 & $.824\!\pm\! .015$ & $.434\!\pm\! .011$ & $.851\!\pm\! .012$ & $2.270\!\pm\! 0.369$\\
Single source E0 & F & 5 & $.640\!\pm\! .003$ & $.505\!\pm\! .002$ & $.830\!\pm\! .003$ & $1.642\!\pm\! 0.112$\\
Single source E0 & N & 5 & $.716\!\pm\! .004$ & $.467\!\pm\! .002$ & $.853\!\pm\! .003$ & $6.981\!\pm\! 0.631$\\
Single source E1 & F & 5 & $.743\!\pm\! .008$ & $.492\!\pm\! .003$ & $.871\!\pm\! .006$ & $0.373\!\pm\! 0.019$\\
Single source E1 & N & 5 & $.813\!\pm\! .005$ & $.440\!\pm\! .002$ & $.887\!\pm\! .006$ & $0.747\!\pm\! 0.216$\\
Single source E2 & F & 5 & $.811\!\pm\! .004$ & $.470\!\pm\! .002$ & $.878\!\pm\! .008$ & $0.406\!\pm\! 0.096$\\
Single source E2 & N & 5 & $.852\!\pm\! .005$ & $.424\!\pm\! .003$ & $.893\!\pm\! .006$ & $0.811\!\pm\! 0.218$\\
Single source E3 & F & 5 & $.714\!\pm\! .006$ & $.496\!\pm\! .003$ & $.860\!\pm\! .007$ & $0.491\!\pm\! 0.123$\\
Single source E3 & N & 5 & $.747\!\pm\! .010$ & $.459\!\pm\! .006$ & $.879\!\pm\! .005$ & $0.704\!\pm\! 0.167$\\
\midrule
\multicolumn{7}{l}{\emph{Distribution control}}\\
Mean collapse & F & 5 & $.784\!\pm\! .010$ & $.668\!\pm\! .016$ & --- & $3.888\!\pm\! 0.000$\\
Mean collapse & N & 5 & $.833\!\pm\! .005$ & $.596\!\pm\! .006$ & --- & $6.709\!\pm\! 0.000$\\
\midrule
\multicolumn{7}{l}{\emph{Separate TVSD data setting}}\\
Flow Matching [TVSD] & F & 2 & $.801\!\pm\! .005$ & $.198\!\pm\! .001$ & $.842\!\pm\! .006$ & $0.021\!\pm\! 0.005$\\
Flow Matching [TVSD] & N & 2 & $.834\!\pm\! .003$ & $.203\!\pm\! .000$ & $.855\!\pm\! .001$ & $0.080\!\pm\! 0.009$\\
\bottomrule
\end{tabular*}
\end{table}
\clearpage

\section{Distributional Calibration and Dependence}
\label{app:distribution-diagnostics}

\begin{figure}[!htbp]
\centering
\includegraphics[width=.68\textwidth]{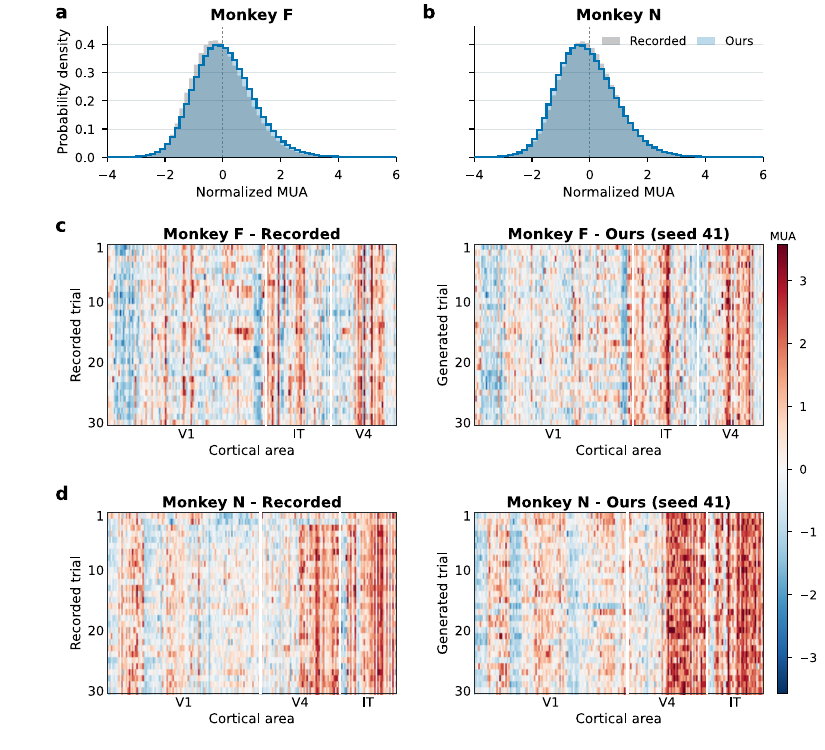}
\caption{\textbf{Full population samples and pooled response distributions.}
(a,b) Recorded and seed-41 generated MUA for Monkeys F and N, pooled over
100 images, 30 trials, and all channels. Separately normalized histograms
share bins over $[-4,6]$, retaining $>99.98\%$ of values; histogram
intersections ($\sum_b\min(p_b,q_b)\Delta_b$) are $.948$ and $.974$. (c,d) All 30 recorded trials and 30 IID
samples for the horse stimulus (zero-based index 050). Native channel order is
V1--IT--V4 for F and V1--V4--IT for N; white lines mark area boundaries.
Uncentered heatmaps share the joint $99.5$th-percentile limit $\pm3.577$.}
\label{fig:trial-distributions-full}
\end{figure}

Variance ratios and correlation errors assess calibration and dependence
(Table~\ref{tab:generation-diagnostics}); Figure~\ref{fig:trial-distributions-full}
shows the full population samples and pooled response distributions.

\begin{table}[!htbp]
\caption{\textbf{Variance calibration and population dependence.}
Mean $\pm$ sample SD across seeds 41--45, overall and within each area.
Correlation MAE measures absolute error in the residual-correlation matrix;
the ideal variance ratio is one. CW shuffle independently permutes trials
within each image and channel. Its variance and CRPS are unchanged, while
its NC similarity approaches zero.}
\label{tab:generation-diagnostics}
\centering
\footnotesize
\setlength{\tabcolsep}{1.5pt}
\begin{tabular*}{\textwidth}{@{\extracolsep{\fill}}lllcccc@{}}
\toprule
Animal & Metric & Entry & Overall & V1 & V4 & IT\\
\midrule
Monkey F & Corr. MAE $\downarrow$ & FM (ours) & $.051\pm.002$ & $.050\pm.002$ & $.076\pm.008$ & $.053\pm.006$\\
& & DDPM & $.059\pm.002$ & $.062\pm.002$ & $.079\pm.003$ & $.056\pm.002$\\
& & CW shuffle & $.083\pm{<}.001$ & $.098\pm{<}.001$ & $.125\pm{<}.001$ & $.098\pm{<}.001$\\
\addlinespace[2pt]
& Var. ratio & FM (ours) & $1.07\pm.03$ & $1.04\pm.04$ & $1.13\pm.03$ & $1.10\pm.03$\\
& & DDPM & $.97\pm.04$ & $.94\pm.04$ & $1.04\pm.05$ & $.99\pm.04$\\
\addlinespace[2pt]
& NC sim. $\uparrow$ & CW shuffle & $.0027\pm.0025$ & $.0017\pm.0046$ & $.0010\pm.0186$ & $.0004\pm.0125$\\
\midrule
Monkey N & Corr. MAE $\downarrow$ & FM (ours) & $.081\pm.003$ & $.081\pm.005$ & $.096\pm.006$ & $.105\pm.011$\\
& & DDPM & $.097\pm.001$ & $.106\pm.003$ & $.110\pm.002$ & $.106\pm.005$\\
& & CW shuffle & $.127\pm{<}.001$ & $.153\pm{<}.001$ & $.151\pm{<}.001$ & $.197\pm{<}.001$\\
\addlinespace[2pt]
& Var. ratio & FM (ours) & $1.05\pm.02$ & $1.02\pm.03$ & $1.08\pm.02$ & $1.06\pm.05$\\
& & DDPM & $.94\pm.04$ & $.93\pm.04$ & $.95\pm.03$ & $.95\pm.03$\\
\addlinespace[2pt]
& NC sim. $\uparrow$ & CW shuffle & $-.0003\pm.0024$ & $-.0010\pm.0034$ & $-.0022\pm.0085$ & $-.0073\pm.0100$\\
\bottomrule
\end{tabular*}
\end{table}

\FloatBarrier

\clearpage
\section{Visual Sources and Architectural Controls}
\label{app:architecture-controls}

The grouped rows in Tables~\ref{tab:regional-metrics-overall}--\ref{tab:regional-metrics-it}
separate response formulation, visual routing, area inputs, FFN capacity, and
visual source composition.

\subsection{Visual source composition}
\label{app:single-source}
Single-source models retain one visual source; all-ResNet and all-DINO models
use four depths from one backbone family. Their settings are given in
Appendix~\ref{app:protocol}, and their full metrics are reported with the
other controls in Appendix~\ref{app:regional-metrics}.

The E0--E2 comparison connects source availability to the regional routing
preferences in Figure~\ref{fig:region}(a). We compare E0 against E2 in V1 and
E2 against E0 in V4 and IT, pairing training seeds. Positive MCP margins
and CRPS reductions favor the first source in each comparison. For Monkey F,
the MCP margins in (V1, V4, IT) order are $(.0600,.0593,.1713)$, with CRPS
reductions $(.0264,.0177,.0357)$. For Monkey N, the corresponding margins
are $(.0369,.0630,.1364)$ and reductions $(.0190,.0190,.0426)$. All six
comparisons favor the same source in every one of the five seeds.

\subsection{Routing, FFN capacity, and area information}
The channel-only control (C) omits the shared image-dependent routing term
while retaining all four visual feature banks.
The Shared FFN control retains one $256\!\rightarrow\!1024\!\rightarrow\!256$
shared FFN and removes the six routed FFN experts and their router, while
preserving all four visual experts. It separates internal FFN capacity from
visual-source routing.

The no-area-embedding and all-channel-loss controls separately test the
area embedding and loss weighting. The region-blind model removes area-derived
inputs and uses an all-channel mean loss; its area associations are analyzed
in Appendix~\ref{app:routing-analysis}. All of these controls are included
in the same overall and regional result tables.

\clearpage
\section{Cortical Routing Organization}
\label{app:routing-analysis}
\label{app:routing-replication}

We examine the cortical organization of learned visual preferences across training seeds, including a region-blind control that excludes area labels from both model inputs and training loss. Across the five main flow-matching seeds (41--45), source-centered channel routing profiles correlate across seeds at \(r=0.863\)--\(0.915\) in Monkey F and \(r=0.897\)--\(0.934\) in Monkey N (area-mean profiles: \(r=0.985\)--\(0.996\) and \(r=0.990\)--\(0.998\)). Cortical area \(R^2\) measures the fraction of variance in the 100-image mean routing profiles associated with area membership (Appendix~\ref{app:protocol}). Across seeds 42--44, its mean is \(29.74\%\) in the main model and \(19.48\%\) in the region-blind model for Monkey F; the corresponding means for Monkey N are \(34.09\%\) and \(20.88\%\). The region-blind values range from \(15.38\%\) to \(24.92\%\) in Monkey F and from \(16.50\%\) to \(29.52\%\) in Monkey N.

Across the three matched seeds, main and region-blind CLR profile correlations range from \(r=0.655\) to \(0.947\) for Monkey F and from \(0.875\) to \(0.960\) for Monkey N. Within the region-blind models, source centered channel profiles correlate across seeds at \(r=0.879\)--\(0.898\) for Monkey F and \(0.802\)--\(0.871\) for Monkey N.

\FloatBarrier

\clearpage
\section{Neural-to-Image Readouts}
\label{app:qualitative-decoding}

\paragraph{Mean and single-trial readouts.}
In Figures~\ref{fig:average-reconstruction} and~\ref{fig:trial-distributions}, a frozen ATM decoder maps each 722-channel population vector from Monkey N to an image using 50 DDPM steps (seed 42) and four SDXL Turbo steps (seed 43). For mean-response decoding in Figure~\ref{fig:average-reconstruction}, we average 30 recorded trials or 30 independent \modelname{} samples (seed 42) prior to decoding, and decode a single deterministic Sensorium CNN prediction. Panel~(a) additionally compares reconstructions produced by a frozen Perceptogram decoder (20 steps, guidance scale 7.5, seed 0). For single-trial decoding in Figure~\ref{fig:trial-distributions}, the same frozen ATM pipeline decodes individual 722-channel responses without trial averaging, displaying 15 unpaired single-trial reconstructions from recorded responses alongside 15 from \modelname{} samples (seed 42) for each stimulus to illustrate trial-to-trial variability in decoded visual content.

\paragraph{Quantitative mean-response decoding.}
Table~\ref{tab:decoder-metrics} reports the full 100-stimulus Monkey N mean-response decoding metrics for both frozen decoders (ATM and Perceptogram), using each decoder's reconstruction from the mean of 30 recorded trials as the reference. On both ATM and Perceptogram, \modelname{} (Flow matching) achieves the highest score across all three metrics (two-way CLIP identification accuracy, PixCorr, and SSIM), outperforming both Sensorium CNN and TBE.

\begin{table}[!htbp]
\caption{\textbf{Mean-response neural-to-image decoding in Monkey N.} Metrics are averaged over 100 repeated test stimuli using each frozen decoder's reconstruction from the 30-trial recorded mean as the reference. \modelname{} (Flow matching) uses the mean of 30 independent samples (seed 42); Sensorium CNN and TBE use single deterministic predictions. Bold marks the best score within each decoder.}
\label{tab:decoder-metrics}
\centering
\footnotesize
\setlength{\tabcolsep}{6pt}
\begin{tabular*}{\textwidth}{@{\extracolsep{\fill}}llccc@{}}
\toprule
Decoder & Model & Two-way CLIP $\uparrow$ & PixCorr $\uparrow$ & SSIM $\uparrow$\\
\midrule
ATM & Sensorium CNN & $71.55\%$ & $.325$ & $.527$\\
 & TBE & $92.34\%$ & $.509$ & $.592$\\
 & \textbf{\modelname{} (Flow matching)} & $\mathbf{94.62\%}$ & $\mathbf{.566}$ & $\mathbf{.622}$\\
\midrule
Perceptogram & Sensorium CNN & $74.96\%$ & $.463$ & $.630$\\
 & TBE & $95.81\%$ & $.592$ & $.668$\\
 & \textbf{\modelname{} (Flow matching)} & $\mathbf{98.29\%}$ & $\mathbf{.679}$ & $\mathbf{.694}$\\
\bottomrule
\end{tabular*}
\end{table}

\paragraph{Single-trial decoded image distribution (energy distance).}
To quantify agreement between single-trial decoded image distributions, we decode all 30 independent samples (IID30, seed 42) from each joint generative head on the \modelname{} backbone (Flow matching, DDPM--DDIM-50, and Gaussian factor) and all 30 recorded trials for each of the 100 repeated test stimuli in both Monkey F and Monkey N, using both frozen decoders (ATM and Perceptogram). Deterministic baselines (Sensorium CNN and TBE) produce one decoded image per stimulus and decoder. For each stimulus, animal, and decoder, we embed reconstructed images with frozen OpenAI CLIP ViT-L/14, L2-normalize each 768-dimensional embedding, and compute the unbiased two-sample U-statistic energy distance
\begin{equation}
\mathcal{E}_U = 2A - B - C,
\label{eq:energy-distance}
\end{equation}
where $A$ is the mean Euclidean distance across all predicted--recorded image pairs, and $B$ and $C$ are the mean Euclidean distances over distinct pairs within the predicted and recorded sets, respectively ($B=0$ for single-point deterministic baselines). Lower values indicate closer agreement with the recorded single-trial decoded distribution. Table~\ref{tab:energy-distance} reports the mean energy distance across 100 stimuli for each animal--decoder condition and the equal-weighted overall average across all 400 groups. All three joint generative heads on the \modelname{} backbone closely match the recorded decoded image distributions across both decoders and both animals, outperforming deterministic baselines by more than an order of magnitude, with Flow matching achieving the lowest distance in every condition. Paired stimulus bootstrap 95\% confidence intervals over the 100 test stimuli further confirm Flow matching's lower overall distance relative to both DDPM--DDIM-50 (difference $+0.0067$, $[+0.0028, +0.0109]$) and Gaussian factor ($+0.0081$, $[+0.0045, +0.0117]$), whereas DDPM--DDIM-50 and Gaussian factor are statistically comparable ($+0.0014$, $[-0.0029, +0.0056]$).

\begin{table}[!htbp]
\caption{\textbf{Single-trial decoded image distribution alignment (CLIP energy distance $\downarrow$).} Unbiased two-sample U-statistic energy distance ($2A - B - C$) in L2-normalized CLIP ViT-L/14 embedding space relative to 30 recorded single-trial reconstructions, averaged over 100 stimuli per animal and decoder. Overall averages equally across both animals (F, N) and both decoders (ATM, Perceptogram; 400 groups total). Generative heads use 30 IID samples (seed 42); Sensorium CNN and TBE use single deterministic predictions. Bold marks the lowest energy distance in each column.}
\label{tab:energy-distance}
\centering
\footnotesize
\setlength{\tabcolsep}{4pt}
\begin{tabular*}{\textwidth}{@{\extracolsep{\fill}}lccccc@{}}
\toprule
& \multicolumn{2}{c}{ATM} & \multicolumn{2}{c}{Perceptogram} & \\
\cmidrule(lr){2-3}\cmidrule(lr){4-5}
Model & Monkey F & Monkey N & Monkey F & Monkey N & Overall $\downarrow$\\
\midrule
Sensorium CNN & $1.0825$ & $1.0286$ & $0.9556$ & $0.9664$ & $1.0083$\\
TBE & $0.8281$ & $0.7733$ & $0.7341$ & $0.7789$ & $0.7786$\\
\midrule
\textbf{Flow matching (\modelname{} backbone)} & $\mathbf{0.0417}$ & $\mathbf{0.0575}$ & $\mathbf{0.0450}$ & $\mathbf{0.0456}$ & $\mathbf{0.0474}$\\
DDPM--DDIM-50 (\modelname{} backbone) & $0.0469$ & $0.0709$ & $0.0483$ & $0.0506$ & $0.0542$\\
Gaussian factor (\modelname{} backbone) & $0.0458$ & $0.0680$ & $0.0517$ & $0.0565$ & $0.0555$\\
\bottomrule
\end{tabular*}
\end{table}
\FloatBarrier

\paragraph{Area-specific route masking.}
For each of 12 area--expert pairs in Figure~\ref{fig:region}(b,c), we set that expert's logit to $-\infty$ for channels in the target area and renormalize the remaining three weights. Other areas retain their routing weights. We use the frozen main model (seed 42) and the same 15 antithetic noise pairs for all conditions. Each decoder (ATM or Perceptogram) reconstructs an image from the mean response. For each animal and decoder, the reference is the reconstruction from the recorded mean. We subtract masked from unmasked similarity to that reference and average over 100 stimuli for pixel correlation, structural similarity and CLIP cosine similarity. Ribbons show only positive decreases. Table~\ref{tab:route-mask-fn} reports the equal-weighted monkey-pooled drops across all 12 routes together with 95\% paired bootstrap confidence intervals over the 100 stimuli (10,000 resamples).

\begin{table}[!htbp]
\caption{\textbf{Monkey-pooled area-specific route-masking effects.} Mean similarity drop (unmasked minus masked, relative to recorded-mean reconstructions) averaged equally across Monkeys F and N over 100 stimuli, with 95\% paired bootstrap confidence intervals in brackets (10,000 resamples). Positive values indicate degradation; $^*$ marks 95\% CIs strictly above zero, and bold marks the largest drop within each area and metric.}
\label{tab:route-mask-fn}
\centering
\footnotesize
\renewcommand{\arraystretch}{1.28}
\setlength{\tabcolsep}{3pt}
\begin{tabular*}{\textwidth}{@{\extracolsep{\fill}}llcccccc@{}}
\toprule
& & \multicolumn{3}{c}{ATM} & \multicolumn{3}{c}{Perceptogram}\\
\cmidrule(lr){3-5}\cmidrule(lr){6-8}
Area & Expert & PixCorr & SSIM & CLIP & PixCorr & SSIM & CLIP\\
\midrule
V1 & E0 & \shortstack{$\mathbf{+.058}^*$\\\tiny$[+.035,+.081]$} & \shortstack{$\mathbf{+.011}^*$\\\tiny$[+.001,+.020]$} & \shortstack{$\mathbf{+.019}^*$\\\tiny$[+.009,+.030]$} & \shortstack{$\mathbf{+.064}^*$\\\tiny$[+.049,+.079]$} & \shortstack{$\mathbf{+.020}^*$\\\tiny$[+.013,+.027]$} & \shortstack{$\mathbf{+.014}^*$\\\tiny$[+.007,+.020]$}\\
 & E1 & \shortstack{$+.004$\\\tiny$[-.006,+.014]$} & \shortstack{$+.006^*$\\\tiny$[.000,+.011]$} & \shortstack{$+.005$\\\tiny$[-.001,+.013]$} & \shortstack{$+.001$\\\tiny$[-.004,+.007]$} & \shortstack{$+.007^*$\\\tiny$[+.003,+.011]$} & \shortstack{$+.003$\\\tiny$[-.001,+.008]$}\\
 & E2 & \shortstack{$+.005$\\\tiny$[-.006,+.016]$} & \shortstack{$+.007^*$\\\tiny$[+.002,+.012]$} & \shortstack{$+.005$\\\tiny$[-.001,+.010]$} & \shortstack{$+.008^*$\\\tiny$[.000,+.015]$} & \shortstack{$+.011^*$\\\tiny$[+.007,+.015]$} & \shortstack{$+.004$\\\tiny$[-.001,+.009]$}\\
 & E3 & \shortstack{$-.004$\\\tiny$[-.009,+.001]$} & \shortstack{$-.004$\\\tiny$[-.006,-.001]$} & \shortstack{$-.006$\\\tiny$[-.010,-.002]$} & \shortstack{$.000$\\\tiny$[-.003,+.003]$} & \shortstack{$.000$\\\tiny$[-.003,+.002]$} & \shortstack{$-.001$\\\tiny$[-.005,+.002]$}\\
\midrule
V4 & E0 & \shortstack{$+.004$\\\tiny$[-.009,+.017]$} & \shortstack{$-.002$\\\tiny$[-.007,+.003]$} & \shortstack{$.000$\\\tiny$[-.007,+.007]$} & \shortstack{$+.016^*$\\\tiny$[+.008,+.024]$} & \shortstack{$+.007^*$\\\tiny$[+.003,+.011]$} & \shortstack{$.000$\\\tiny$[-.005,+.006]$}\\
 & E1 & \shortstack{$+.015^*$\\\tiny$[+.004,+.025]$} & \shortstack{$+.006$\\\tiny$[.000,+.012]$} & \shortstack{$+.005$\\\tiny$[-.001,+.012]$} & \shortstack{$+.012^*$\\\tiny$[+.006,+.019]$} & \shortstack{$+.003$\\\tiny$[.000,+.007]$} & \shortstack{$+.004$\\\tiny$[-.001,+.009]$}\\
 & E2 & \shortstack{$\mathbf{+.052}^*$\\\tiny$[+.036,+.069]$} & \shortstack{$\mathbf{+.022}^*$\\\tiny$[+.013,+.031]$} & \shortstack{$\mathbf{+.032}^*$\\\tiny$[+.021,+.043]$} & \shortstack{$\mathbf{+.032}^*$\\\tiny$[+.022,+.042]$} & \shortstack{$\mathbf{+.015}^*$\\\tiny$[+.007,+.023]$} & \shortstack{$\mathbf{+.018}^*$\\\tiny$[+.011,+.027]$}\\
 & E3 & \shortstack{$-.004$\\\tiny$[-.012,+.005]$} & \shortstack{$-.003$\\\tiny$[-.008,+.001]$} & \shortstack{$-.003$\\\tiny$[-.007,+.002]$} & \shortstack{$+.001$\\\tiny$[-.004,+.006]$} & \shortstack{$.000$\\\tiny$[-.003,+.003]$} & \shortstack{$+.002$\\\tiny$[-.002,+.006]$}\\
\midrule
IT & E0 & \shortstack{$-.003$\\\tiny$[-.015,+.010]$} & \shortstack{$-.005$\\\tiny$[-.011,+.002]$} & \shortstack{$+.002$\\\tiny$[-.007,+.010]$} & \shortstack{$+.014^*$\\\tiny$[+.006,+.022]$} & \shortstack{$+.013^*$\\\tiny$[+.007,+.019]$} & \shortstack{$+.003$\\\tiny$[-.003,+.008]$}\\
 & E1 & \shortstack{$+.002$\\\tiny$[-.009,+.014]$} & \shortstack{$.000$\\\tiny$[-.005,+.005]$} & \shortstack{$-.002$\\\tiny$[-.008,+.005]$} & \shortstack{$+.007^*$\\\tiny$[.000,+.015]$} & \shortstack{$+.007^*$\\\tiny$[+.002,+.011]$} & \shortstack{$+.002$\\\tiny$[-.003,+.007]$}\\
 & E2 & \shortstack{$\mathbf{+.060}^*$\\\tiny$[+.040,+.080]$} & \shortstack{$\mathbf{+.031}^*$\\\tiny$[+.020,+.042]$} & \shortstack{$\mathbf{+.042}^*$\\\tiny$[+.030,+.054]$} & \shortstack{$\mathbf{+.056}^*$\\\tiny$[+.042,+.069]$} & \shortstack{$\mathbf{+.024}^*$\\\tiny$[+.016,+.032]$} & \shortstack{$\mathbf{+.027}^*$\\\tiny$[+.019,+.034]$}\\
 & E3 & \shortstack{$+.015^*$\\\tiny$[+.001,+.029]$} & \shortstack{$+.006$\\\tiny$[-.001,+.013]$} & \shortstack{$+.014^*$\\\tiny$[+.003,+.026]$} & \shortstack{$+.007$\\\tiny$[-.005,+.021]$} & \shortstack{$.000$\\\tiny$[-.006,+.005]$} & \shortstack{$+.007^*$\\\tiny$[.000,+.015]$}\\
\bottomrule
\end{tabular*}
\end{table}
\FloatBarrier

\end{document}